\let\stGDAbibliographystyle\bibliographystyle
\renewcommand{\bibliographystyle}[1]{}
\documentclass[sn-mathphys]{sn-jnl}
\let\bibliographystyle\stGDAbibliographystyle
\usepackage{indentfirst}
\usepackage{graphicx}
\usepackage{subfigure}
\usepackage{float}
\usepackage{etoolbox}
\usepackage{bbding}
\usepackage{pifont}
\usepackage{chngpage}
\usepackage{makecell}

\usepackage{array}
\usepackage{caption}
\makeatletter
\patchcmd{\ps@headings}
{\hbox to \hsize{\hfill Springer Nature 2021 \LaTeX\ template\hfill}}
{\hbox to \hsize{}}
{}
{}
\patchcmd{\ps@titlepage}
{\hbox to \hsize{\hfill Springer Nature 2021 \LaTeX\ template\hfill}}
{\hbox to \hsize{}}
{}
{}
\makeatother
\makeatletter
\patchcmd{\ps@headings}
{\hbox to \hsize{\hfill Springer Nature 2021 \LaTeX\ template\hfill}}
{\hbox to \hsize{}}
{}
{}
\patchcmd{\ps@headings}
{\hbox to \hsize{\hfill Springer Nature 2021 \LaTeX\ template\hfill}}
{\hbox to \hsize{}}
{}
{}
\patchcmd{\ps@titlepage}
{\hbox to \hsize{\hfill Springer Nature 2021 \LaTeX\ template\hfill}}
{\hbox to \hsize{}}
{}
{}
\makeatother

\usepackage{booktabs,multirow}

\begin{document}

\title[stGDA]{Graph Fourier Enhancement and Dual Attention for Spatial Transcriptomics Clustering\\
}

\author{
	\begin{minipage}[t]{0.28\textwidth} 
		\centering
		\textbf{1\textsuperscript{st} Jianping Mei}\\[2pt]
		\footnotesize
		\textit{College of Computer and}\\
		\textit{Information Science}\\
		\textit{Southwest University}\\
		Chongqing, China\\
		\texttt{meijanpn@gmail.com}
	\end{minipage}
	\begin{minipage}[t]{0.28\textwidth}
		\centering
		\textbf{2\textsuperscript{nd} Yuxin Sun}\\[2pt]
		\footnotesize
		\textit{College of Computer and}\\
		\textit{Information Science}\\
		\textit{Southwest University}\\
		Chongqing, China\\
		\texttt{1065029164@qq.com}
	\end{minipage}
}

\abstract{Spatial transcriptomics offers an important approach for identifying tissue regions with distinct molecular characteristics, yet expression noise and heterogeneous neighborhood relationships still constrain the reliability of spatial clustering. Existing graph-based methods are prone to being limited by local context and lack collaborative modeling of transcriptional expression and spatial information. To address these issues, this paper proposes a Graph Fourier Enhanced Dual Attention Network (stGDA) for spatial transcriptomics clustering, which integrates global expression optimization with adaptive multi-view interaction. The core of the method is to integrate raw and enhanced expression at both the graph structure and representation levels, thereby expanding spatial context while preserving a learning channel for transcriptional details. Furthermore, through spatial topology reconstruction, it coordinates neighborhood fusion and embedding learning using a shared structural reference. Competitive clustering performance is achieved on the DLPFC and human breast cancer dataset HBC, validating the effectiveness of the proposed stGDA in identifying cortical structures and cancer subregions.}


\maketitle

\renewcommand{\R}{\mathbb{R}}
\newcommand{\Loss}{\mathcal{L}}
\newcommand{\softmax}{\operatorname{softmax}}

\section{Introduction}
Spatial transcriptomics links genome-wide molecular measurements with their locations in intact tissue, making spatial domain identification a crucial step in understanding tissue organization~\cite{rao,stahl,giotto,squidpy}. However, sparse and noisy expression can obscure shared transcriptional programs~\cite{outlierautoencoder,predictionsamplinglf,multimetriclf,robustsparself,nonnegativemissingdata}, and neighboring spots may belong to distinct biological regions. Therefore, effective clustering must both recover informative expression patterns and prevent spatial proximity from suppressing molecular heterogeneity~\cite{bayesspace,spatialpca,banksy}.

In recent years, graph-based methods have learned tissue representations through complementary spatial and transcriptional neighborhoods~\cite{spagcn,stagate,deepst,graphst,spaceflow}. Spatial-MGCN combines multi-view graph convolution with attention~\cite{mgcn,sdgnn,symnnlfa,twostream,graphlatent,neulft,depthnlft}, while MAFN identifies spatial domains via adaptive fusion~\cite{mafn,proxadmm,highorder,communitynmf,fcanmopso,mei2024dual,mo2024semi,li2025semi}. However, local message passing may still be insufficient to express broad tissue patterns~\cite{pagerankgcn,timefreqgcn,sgddyg}, and expression neighborhoods constructed before denoising may propagate unreliable associations~\cite{symnnlfa,depthnlft,mnl,weightedgraph,secondnmf,robustspatiotemporallf,temporalconstrainttensor,temporalregularizedtraffic,visualtensorcompletion}. SpaGFT introduces spatial graph Fourier representations for signal enhancement~\cite{spagft,pvtransformer,batteryssm,batteryrul}, and DeepGFT further incorporates gene- and spot-related spectral information into deep learning~\cite{deepgft}. Despite these advances, spectral enhancement itself does not answer how original and enhanced neighborhoods should interact. In particular, unconstrained graph mixing may weaken spatial structure~\cite{biregularizedcommunitynmf,pmicommunitynmf,triplefactorgraph}, while fusion only at the embedding layer cannot correct the neighborhoods used during encoding~\cite{fmvpci,structurepreservingattention,crossmodalityimagefusion}. This motivates a coordinated treatment of global expression enhancement and structurally controlled
information integration.

To address the above deficiencies, this paper proposes stGDA, a graph Fourier enhanced dual attention network for spatial transcriptomics clustering. The framework links spatial low-frequency expression optimization with graph interaction, enabling broad tissue context to participate in neighborhood learning while preserving the original expression path. Dual attention further coordinates topological information exchange and view-specific representation fusion, and spatial reconstruction unifies the two stages with tissue geometry. The main contributions of this paper are as follows:

\begin{itemize}
	\item A spatial spectral enhancement strategy is designed, which leverages low-frequency tissue information to recover global expression context, providing a complement to local graph encoding while preserving the original transcriptional view.
	\item A structure-constrained dual attention architecture is constructed, which jointly performs heterogeneous neighborhood interaction and embedding integration, and uses shared spatial structure to supervise topological alignment and complementary representation learning.
	\item Competitive spatial clustering performance is presented on the DLPFC and HBC datasets, validating that stGDA can achieve efficient spatial domain identification.
\end{itemize}

\begin{figure*}[t]
	\centering\includegraphics[width=\textwidth]{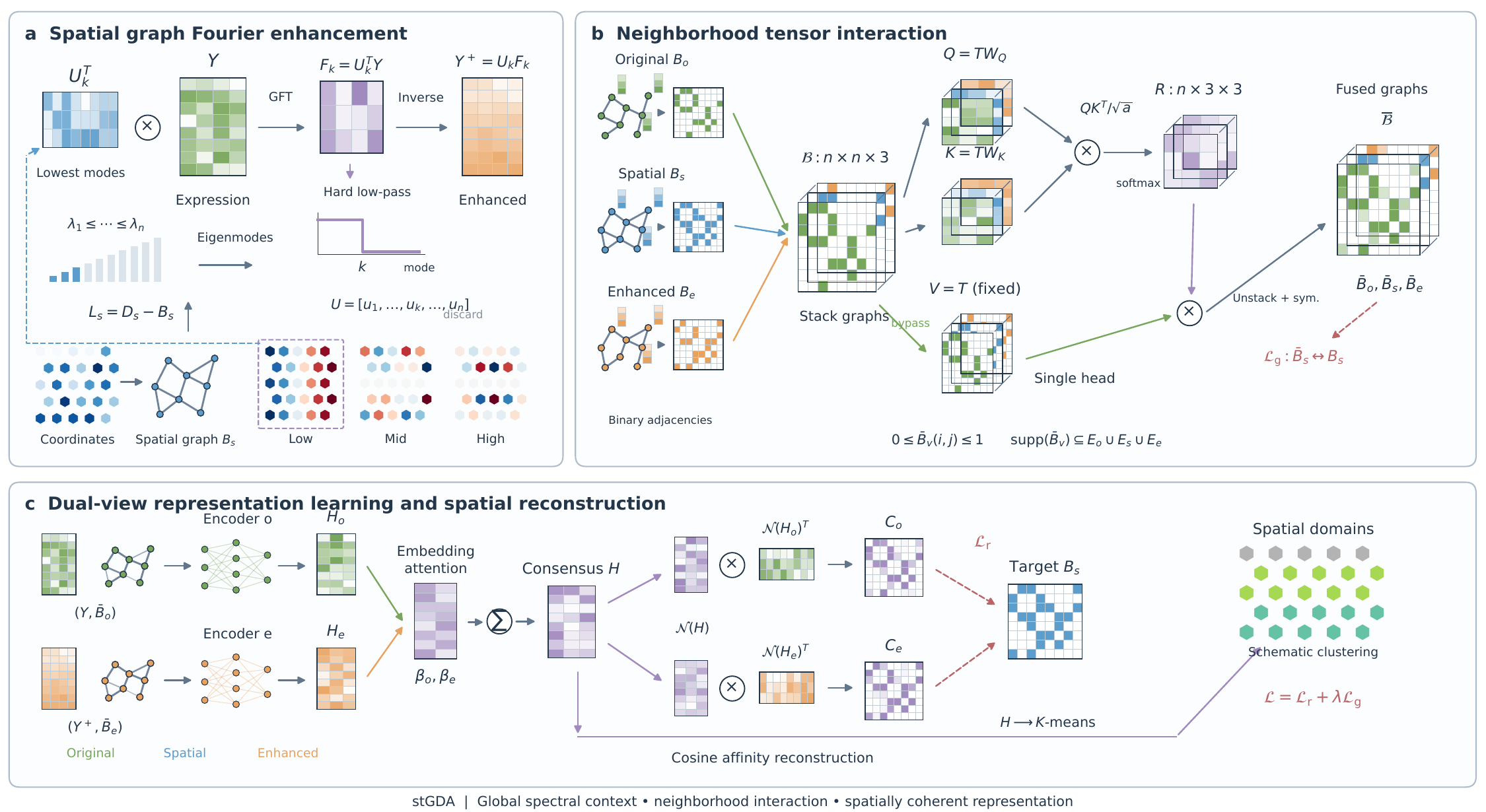}
	\caption{The stGDA framework. (a) Spatial Fourier modes transform noisy expression into low-frequency reconstructed expression. (b) The binary adjacency matrices of raw expression, spatial information, and enhanced expression form a graph tensor, and an attention mechanism enables adaptive interaction and integration of the three weighted graphs. (c) Independent graph encoders and embedding attention produce consensus representations. The two consensus cross-view affinity matrices reconstruct the original spatial topology, which simultaneously constrains the fused spatial graph.}
	\label{fig:framework}\end{figure*}

\section{Methodology}
\subsection{Overview}
The proposed framework coordinates spectral enhancement, graph interaction, and embedding fusion for spatial clustering, as shown in Fig.~\ref{fig:framework}. The core objective is to enable neighborhood learning to exploit global expression context before view-specific encoding. To this end, spatial low-frequency reconstruction first generates enhanced expression, whose neighborhood graph interacts jointly with the raw feature graph and the spatial graph. Subsequently, two independent encoders extract complementary representations, and adaptive embedding fusion produces a consensus embedding. Spatial reconstruction links graph adaptation and representation learning through the same spatial reference, promoting the formation of coherent spatial domains without introducing an additional expression decoder.

\subsection{Graph Construction}
To describe physical proximity and transcriptional similarity separately, let $Y\in\R^{n\times d}$ denote the preprocessed expression matrix and $c_i\in\R^2$ be the coordinates of spot $i$. Two undirected graphs with adjacency matrices $B_s$ and $B_o$ are constructed~\cite{mgcn,mafn}. The spatial adjacency is defined as

\begin{equation}
[B_s]_{ij}=\begin{cases}
1,&0<\|c_i-c_j\|_2\le\delta,\\
0,&\text{otherwise},
\end{cases}\label{eq:spatial}
\end{equation}

where $\delta$ is a distance threshold matching the units of spatial coordinates. By symmetrizing the cosine nearest-neighbor relation, the transcriptional adjacency is obtained as

\begin{equation}
[B_o]_{ij}=\begin{cases}
1,&i\ne j,\ j\in\mathcal K_q(y_i)\ \lor\ i\in\mathcal K_q(y_j),\\
0,&\text{otherwise},
\end{cases}\label{eq:feature}
\end{equation}

where $\mathcal K_q$ returns the $q$ most similar spots and handles ties in a deterministic manner. Both graphs are binary with zero diagonals. The spatial graph provides the geometric basis for spectral enhancement, while the feature graph preserves transcriptional associations that may transcend adjacent tissue locations~\cite{maocomplexnetwork,simvgnets,maoconstructionvgn,metapathmirna}.

\subsection{Spatial Graph Fourier Enhancement}
Relying solely on local aggregation may be insufficient to fully recover expression programs distributed across the entire slice. Therefore, this paper introduces a spectral enhancement path based on the spatial graph~\cite{densitypeakspectral,darkan,dwsen}. Drawing on the spatial signal representation of SpaGFT~\cite{spagft,hrstlr,kalmanlatent}, we define

\begin{equation}
L_s=D_s-B_s=U\Lambda U^\top,\quad
D_s=\operatorname{diag}(B_s\mathbf1),
\end{equation}

where $U^\top U=I$ and $\Lambda=\operatorname{diag}(\lambda_1,\ldots,\lambda_n)$, with $\lambda_1\le\cdots\le\lambda_n$. Each column of $Y$ is a signal over spatial spots, and $U^\top Y$ represents its graph Fourier coefficients. A hard low-pass filter retains only the first $k$ modes:

\begin{equation}
F_k=U_k^\top Y,\qquad
Y^+=U_kF_k=U_kU_k^\top Y.\label{eq:projection}
\end{equation}

where $U_k\in\R^{n\times k}$ consists of the eigenvectors corresponding to the smallest eigenvalues. Unlike the decaying response $(1+c\lambda)^{-1}$ adopted by SpaGFT, the retained modes have unit gain, while the remaining modes are removed. The inverse transform then restores the enhanced expression to the original $n\times d$ spot--gene space. Although DeepGFT considers both gene and spot spectra~\cite{deepgft,multilayerlatent,dsdnlfm,adaptivefactor}, this path in our work specifically exploits spatial modes to optimize expression before constructing neighborhoods.

The projection in Eq.~\eqref{eq:projection} can reduce the degree of spatial signal variation because

\begin{equation}
\operatorname{tr}((Y^+)^\top L_sY^+)
=\sum_{\ell=1}^{k}\lambda_\ell\|u_\ell^\top Y\|_2^2
\le\operatorname{tr}(Y^\top L_sY).
\end{equation}

Unlike aggregation operators with a fixed number of hops, $U_kU_k^\top$ can connect distant spots within the same connected component, thereby providing global spatial context for denoising~\cite{dimensionpreservedtraffic}. Considering that filtering may also remove sharper variations, we retain the original expression as a complementary view. Substituting $Y^+$ into Eq.~\eqref{eq:feature} yields the enhanced graph $B_e$. All zero-frequency modes are retained; if the truncation point falls within repeated eigenvalues, it is extended to the complete degenerate eigensubspace. The enhanced expression and the three initial graphs remain fixed during training.

\subsection{Graph Interaction via Tensor Attention}
The three graphs emphasize different aspects of tissue organization, but their reliability may vary across spots. To exchange complementary information before encoding~\cite{dynamicgraphmixer,spatiotemporalgnnlf,pidweightednetworks}, this paper extends the tensor attention mechanism of TTAE~\cite{sdgnn,neulft,ttae,saliencyatt} from latent features to neighborhood matrices~\cite{attentionneuralfactor,selfattendingtucker,visibilityattention}. Stacking the adjacency matrices yields $\mathcal B\in\R^{n\times n\times3}$~\cite{neuraltucker,autoneuraltucker,tensorcausalconv,tensororthcompression}. For each spot, the corresponding three adjacency rows are arranged as

\begin{equation}
T_i=[B_o(i,:);B_s(i,:);B_e(i,:)]\in\R^{3\times n}.
\end{equation}

A single attention head computes the Query and Key projections while retaining the input adjacency rows as fixed Value:

\begin{equation}
Q_i=T_iW_Q,\quad K_i=T_iW_K,\quad V_i=T_i,
\end{equation}
\begin{equation}
R_i=\softmax_{\mathrm{row}}(Q_iK_i^\top/\sqrt a),\quad J_i=R_iV_i,
\end{equation}

where $W_Q,W_K\in\R^{n\times a}$ are trainable and $R_i\in\R^{3\times3}$ mixes views for the same spot. No learned Value or output projection is applied. Denoting the view-$v$ output by $J_v$, we obtain

\begin{equation}
[J_v]_{ij}=\sum_{u\in\{o,s,e\}}[R_i]_{vu}[B_u]_{ij},\quad
\bar B_v=\tfrac12(J_v+J_v^\top).\label{eq:mix}
\end{equation}

Each fused edge is obtained as a convex combination of the original binary relations, so after symmetrization it still preserves edge weights within the unit interval and the support of candidate neighborhoods:

\begin{equation}
0\le[\bar B_v]_{ij}\le1,\qquad
\operatorname{supp}(\bar B_v)\subseteq E_o\cup E_s\cup E_e.
\end{equation}

Therefore, graph interaction redistributes the strength of existing candidate relations without producing arbitrary dense connections. When the softmax scores are finite, its nonzero support is usually equal to the union of the neighborhoods. To suppress spatial drift during interaction, a constraint is imposed on the fused spatial adjacency:

\begin{equation}
\Loss_{\mathrm g}=\frac{1}{n(n-1)}
\sum_{i\ne j}([\bar B_s]_{ij}-[B_s]_{ij})^2.\label{eq:graphloss}
\end{equation}

This objective anchors topological adaptation to physical structure while allowing information from expression sources to participate in the interaction through shared attention parameters.

\subsection{Dual-View Encoding and Adaptive Fusion}
After neighborhood interaction, the original and enhanced expressions still contain different information. Therefore, this paper uses independent graph encoders to preserve their respective representation learning paths~\cite{neighborhoodresonance,nodecollaborationgcn,modulargcn,graphlinearpooling}. Let $G_o^{(0)}=Y$ and $G_e^{(0)}=Y^+$. The graph convolution~\cite{symnnlfa,twostream,graphlatent,gcn,vgae,l1l2lfm,asyncfuzzysgd,networkrepr,dynamicnetwork} is defined as

\begin{equation}
G_v^{(\ell+1)}=\sigma_\ell\!\left(P_vG_v^{(\ell)}\Theta_v^{(\ell)}\right),\quad
P_v=\widehat D_v^{-1/2}(\bar B_v+I)\widehat D_v^{-1/2},
\end{equation}

where $v\in\{o,e\}$ and $\widehat D_v=\operatorname{diag}((\bar B_v+I)\mathbf1)$. The encoders have separate parameters and produce $H_o,H_e\in\R^{n\times h}$. Self-loops are used only for propagation. Hidden layers use ReLU, followed by a linear output layer.

To adaptively adjust the contributions of the two views to different spots~\cite{radarattn,upanets,scrsnet}, the final embedding attention is adopted:

\begin{equation}
p_i=\softmax\!\left(\operatorname{LeakyReLU}([h_{o,i}\Vert h_{e,i}]W_f)\right),
\end{equation}
\begin{equation}
\beta_i=\frac{p_i}{\|p_i\|_2},\qquad
h_i=\beta_{i,o}h_{o,i}+\beta_{i,e}h_{e,i}.\label{eq:embed}
\end{equation}

where $W_f\in\R^{2h\times2}$ and $H=[h_1;\ldots;h_n]$ is the consensus representation. The two-level attention operates at different levels: graph attention coordinates the neighborhoods used for propagation, while embedding attention integrates the complementary semantics learned from these neighborhoods~\cite{neurallatentfactors,nonnegativeautoencoder}.

\subsection{Spatial Topological Reconstruction}
Adaptive fusion also needs to preserve the spatial organization of the learned representations~\cite{bayesianattributedclustering,inductiveattributedclustering,overlappingppi,posteriorneighborhoodlf}. Drawing on the relation construction from fused representations to view representations in AMMGC~\cite{highorder,ammgc,multiconstraint,cryptembedding}, two \emph{consensus-guided affinity matrices} are established between the consensus embedding and each view-specific embedding. Let $\mathcal N$ denote row-wise $\ell_2$ normalization. In matrix form,

\begin{equation}
C_o=\mathcal N(H)\mathcal N(H_o)^\top,\qquad
C_e=\mathcal N(H)\mathcal N(H_e)^\top.\label{eq:affinity}
\end{equation}

For nonzero rows, $[C_v]_{ij}=h_i^\top h_{v,j}/(\|h_i\|_2\|h_{v,j}\|_2)$, with $\epsilon$ used as a lower bound on the norm in computation. Thus, each element describes the cosine relation between consensus spot $i$ and view-specific spot $j$, rather than being limited to representation consistency at the same spot. Aligning the two matrices with the original spatial graph yields

\begin{equation}
\Loss_{\mathrm r}=\frac{1}{2n(n-1)}\sum_{v\in\{o,e\}}
\sum_{i\ne j}([C_v]_{ij}-[B_s]_{ij})^2.\label{eq:relloss}
\end{equation}

Spatial edges encourage representational compatibility, while non-edges suppress affinity relations lacking spatial support. The two view-specific paths are supervised through the same consensus reference, promoting spatial coherence of the representations while preserving independent channels for complementary information. Self-pairs are excluded here, because the absence of self-loops in the adjacency matrix does not imply that the same spot under different representations should be dissimilar. This term is an element-wise reconstruction objective rather than a contrastive learning loss.

\subsection{Model Training}
The model jointly optimizes graph-level structure preservation and representation-level relation reconstruction~\cite{finegrainedtensorregularization,diversifiedtensorreg,adaptiveindustrialdivergence} as follows:

\begin{equation}
\Loss=\Loss_{\mathrm r}+\lambda\Loss_{\mathrm g},\qquad\lambda>0.
\end{equation}

The coefficient $\lambda$ balances the two spatial objectives. Training updates the Query/Key projections, the two encoders, and the embedding attention~\cite{adaptiveadmmlf,momentumbiasedlf,nesterovtensorlf,temporalbiasedqos}, while the spectral basis, the initial graphs, and the Value tensor remain fixed. After row-wise normalization of $H$, $K$-means is used for clustering. The model is trained separately on each slice, with node ordering kept unchanged. Once eigendecomposition is completed, the enhancement operation requires $O(nkd)$ computation, and exact affinity relation reconstruction requires $O(n^2h)$, with memory usage reducible via block-wise computation. This objective assumes that spatial proximity is informative, and thus requires balancing its constraint strength against transcriptional heterogeneity.

\section{Experiment}
\subsection{Datasets and Baselines}

\noindent\textbf{Datasets.} DLPFC measures spatial expression in the human dorsolateral prefrontal cortex~\cite{dlpfc}. This paper selects three slices, 151669, 151670 and 151672, which have five annotated domains. For human breast cancer (HBC), the Visium Block A Section 1 data~\cite{hbc} and the 20 domain annotations from the reference benchmark are used. The statistics of the input data are shown in Table~\ref{tab:data}.

Preprocessing is performed using SCANPY~\cite{scanpy}, removing spots outside the tissue and genes detected in fewer than three spots. Library sizes are normalized to $10^4$, followed by log-transformation and selection of 3000 highly variable genes~\cite{latentstreamselection,threewaystreamselection,fuzzystreamselection}. The same retained spots and expression preprocessing are used across compatible methods. The spatial graph radius corresponds to the first-ring neighbors of Visium, and its specific value is determined according to the coordinate units.

\noindent\textbf{Baselines.} SCANPY adopts an expression-only pipeline consisting of PCA, nearest-neighbor graph construction, and Leiden clustering~\cite{fuzzyincomplete,communitydetect,networkcluster,networkembed}. Spatial-MGCN~\cite{mgcn,proxadmm,communitynmf,fcanmopso} integrates spatial and transcriptional information through multi-view graph convolution and attention. SEDR~\cite{sedr} utilizes a deep autoencoder and graph neural network to integrate spatial and transcriptional information for spatial clustering. These methods provide comparisons for expression clustering and complementary graph fusion strategies, respectively.

\begin{table}[t]
	\caption{The Statistics of the datasets (10x Visium).}
	\label{tab:data}\centering\small
	\begin{tabular}{cccc}\toprule
		Dataset & Spots & Genes & Domains\\\midrule
		151669 & 3636 & 33538 & 5\\
		151670 & 3484 & 33538 & 5\\
		151672 & 3888 & 33538 & 5\\
		HBC & 3798 & 36601 & 20\\\bottomrule
	\end{tabular}
\end{table}

\subsection{Experimental Setup}

stGDA uses the Adam optimizer with a learning rate of $10^{-4}$, trains for 300 epochs, and does not use weight decay. The spectral retention ratio $\rho=k/n$ and the graph preservation coefficient $\lambda$ are the two main parameters, whose sensitivity is analyzed separately below.
The Adjusted Rand Index (ARI)~\cite{ari} and Normalized Mutual Information (NMI)~\cite{nmi} are used to evaluate clustering quality, with larger values indicating greater consistency with annotations. All methods obtain the same number of spatial domains, and the Leiden resolution of SCANPY is adjusted only according to the target number of domains, without using specific label identities.


\begin{table*}[t]
	\caption{The spatial clustering results on different datasets}
	\label{tab:performance}\centering\small
	\resizebox{0.52\textwidth}{!}{
		\begin{tabular}{cccccc}\toprule
			Metric & Method & 151669 & 151670 & 151672 & HBC\\\midrule
			\multirow{4}{*}{ARI} & SCANPY & 0.26 & 0.24 & 0.48 & 0.60\\
			& Spatial-MGCN & 0.35 & 0.32 & 0.77 & 0.64\\
			& SEDR & 0.37 & 0.40 & 0.51 & 0.50\\
			& stGDA & \textbf{0.54} & \textbf{0.60} & \textbf{0.85} & \textbf{0.66}\\\midrule
			\multirow{4}{*}{NMI} & SCANPY & 0.39 & 0.33 & 0.49 & 0.60\\
			& Spatial-MGCN & 0.58 & 0.55 & 0.75 & \textbf{0.68}\\
			& SEDR & 0.54 & 0.56 & 0.62 & 0.67\\
			& stGDA & \textbf{0.63} & \textbf{0.67} & \textbf{0.79} & \textbf{0.68}\\\bottomrule
		\end{tabular}
	}
\end{table*}
\subsection{Performance}

Table~\ref{tab:performance} presents the clustering performance comparison across different datasets. stGDA achieves ARI values of 0.60 and 0.85 on 151670 and 151672, respectively, with absolute improvements of 0.28 and 0.08 over Spatial-MGCN; the corresponding NMI values are 0.67 and 0.79, also showing consistent improvement in this scenario. This result is consistent with the intended role of our method: restoring broad cortical structures before neighborhood propagation is particularly helpful for handling the fragmentation of coherent laminar regions caused by expression noise.
stGDA achieves ARI/NMI of 0.66/0.68 on HBC, with a smaller improvement, reflecting a more complex balance between spatial continuity and tumor-related expression heterogeneity.

The design of this paper provides a mechanistic basis for explaining the above potential differences: spectral enhancement introduces tissue-scale context before graph encoding, graph attention exchanges neighborhood evidence, embedding attention adjusts the contribution of each expression view, and spatial reconstruction further suppresses fused relations that deviate from local tissue geometry.

\begin{figure}[htbp]
	\centering
	\subfigure[]{
		\label{fig:subfig_2a}
		\includegraphics[width=3.8cm]{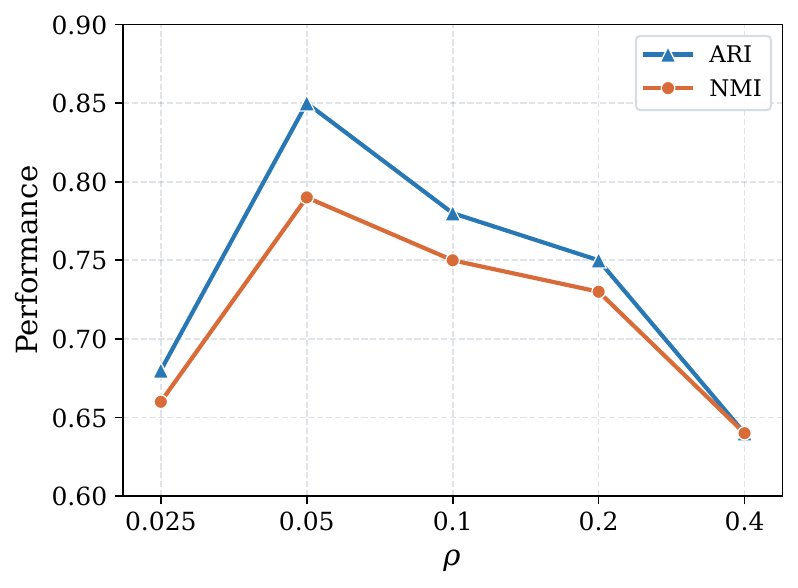}
	}
	\quad
	\subfigure[]{
		\label{fig:subfig_2b}
		\includegraphics[width=3.8cm]{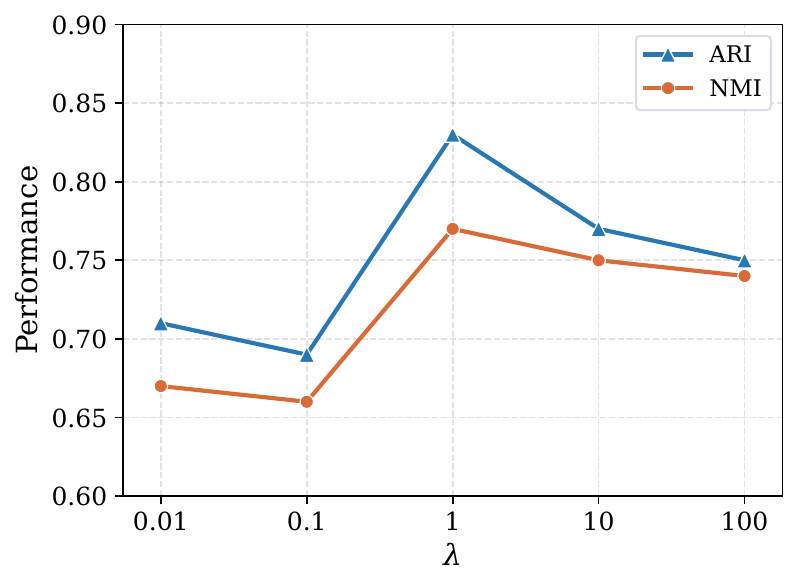}
	}
	\caption{The results of hyperparameter sensitivity analysis on 151672}
	\label{fig:Hyperparameter}
\end{figure}

\begin{table}[t]
	\caption{Ablation experiments on dataset 151670}
	\label{tab:ablation}\centering\small
	\begin{tabular}{ccccc}\toprule
		Metric & w/o GFT & w/o GA & w/o EA & stGDA\\\midrule
		ARI & 0.48 & 0.46 & 0.55 & 0.60\\
		NMI & 0.54 & 0.54 & 0.61 & 0.67\\\bottomrule
	\end{tabular}
\end{table}

\subsection{Analysis of stGDA}

\noindent\textbf{Hyperparameter analysis:} The balance between global enhancement and spatial preservation is mainly determined by two parameters: the spectral retention ratio $\rho=k/n$ controls the number of low-frequency modes used for expression reconstruction; $\lambda$ controls the contribution of the graph preservation loss relative to the relation reconstruction loss. Slice 151672 is selected for sensitivity analysis, examining $\rho\in\{0.025,0.05,0.1,0.2,0.4\}$ and $\lambda\in\{0.01,0.1,1,10,100\}$, respectively. When analyzing one parameter, the other is fixed. Results in Fig.~\ref{fig:Hyperparameter} show that too small a $\rho$ suppresses fine spatial variations, while a larger $\rho$ weakens denoising by retaining more high-frequency variations. Similarly, too small a $\lambda$ allows larger spatial drift, whereas too large a $\lambda$ restricts adaptive graph interaction.

\noindent\textbf{Ablation study:} Three targeted variants are used to evaluate the key modules: ``w/o GFT'' sets $Y^+=Y$ and $B_e=B_o$ to remove spectral enhancement; ``w/o GA'' removes graph attention and directly provides the original graphs to the encoders; ``w/o EA'' replaces embedding attention with equal-weight averaging. The remaining settings are kept consistent with the full model. In the variant without graph attention, $\bar B_s=B_s$, so the graph preservation loss is identically zero.
As shown in Table~\ref{tab:ablation}, removing spectral enhancement or graph attention causes a relatively obvious decline, suggesting that expression optimization and neighborhood interaction address complementary deficiencies, respectively. Replacing embedding attention also leads to performance degradation, consistent with the potential benefit of per-spot view weighting.

\section{Conclusion}

This paper proposes stGDA, a spatial transcriptomics clustering method that synergistically combines graph Fourier enhancement and dual attention. The model uses a spatial low-frequency expression view to complement local graph learning, integrates neighborhood information via tensor attention, and fuses independent expression embeddings under spatial reconstruction constraints, thereby linking global context, adaptive information fusion, and tissue continuity within two loss objectives. Comparative results on DLPFC and HBC summarize the spatial clustering gains and module contributions, validating the effectiveness of stGDA in identifying spatial domains.

%

\bibliography{References_arxiv}


\begin{thebibliography}{120}
\ifx \bisbn   \undefined \def \bisbn  #1{ISBN #1}\fi
\ifx \binits  \undefined \def \binits#1{#1}\fi
\ifx \bauthor  \undefined \def \bauthor#1{#1}\fi
\ifx \batitle  \undefined \def \batitle#1{#1}\fi
\ifx \bjtitle  \undefined \def \bjtitle#1{#1}\fi
\ifx \bvolume  \undefined \def \bvolume#1{\textbf{#1}}\fi
\ifx \byear  \undefined \def \byear#1{#1}\fi
\ifx \bissue  \undefined \def \bissue#1{#1}\fi
\ifx \bfpage  \undefined \def \bfpage#1{#1}\fi
\ifx \blpage  \undefined \def \blpage #1{#1}\fi
\ifx \burl  \undefined \def \burl#1{\textsf{#1}}\fi
\ifx \doiurl  \undefined \def \doiurl#1{\url{https://doi.org/#1}}\fi
\ifx \betal  \undefined \def \betal{\textit{et al.}}\fi
\ifx \binstitute  \undefined \def \binstitute#1{#1}\fi
\ifx \binstitutionaled  \undefined \def \binstitutionaled#1{#1}\fi
\ifx \bctitle  \undefined \def \bctitle#1{#1}\fi
\ifx \beditor  \undefined \def \beditor#1{#1}\fi
\ifx \bpublisher  \undefined \def \bpublisher#1{#1}\fi
\ifx \bbtitle  \undefined \def \bbtitle#1{#1}\fi
\ifx \bedition  \undefined \def \bedition#1{#1}\fi
\ifx \bseriesno  \undefined \def \bseriesno#1{#1}\fi
\ifx \blocation  \undefined \def \blocation#1{#1}\fi
\ifx \bsertitle  \undefined \def \bsertitle#1{#1}\fi
\ifx \bsnm \undefined \def \bsnm#1{#1}\fi
\ifx \bsuffix \undefined \def \bsuffix#1{#1}\fi
\ifx \bparticle \undefined \def \bparticle#1{#1}\fi
\ifx \barticle \undefined \def \barticle#1{#1}\fi
\bibcommenthead
\ifx \bconfdate \undefined \def \bconfdate #1{#1}\fi
\ifx \botherref \undefined \def \botherref #1{#1}\fi
\ifx \url \undefined \def \url#1{\textsf{#1}}\fi
\ifx \bchapter \undefined \def \bchapter#1{#1}\fi
\ifx \bbook \undefined \def \bbook#1{#1}\fi
\ifx \bcomment \undefined \def \bcomment#1{#1}\fi
\ifx \oauthor \undefined \def \oauthor#1{#1}\fi
\ifx \citeauthoryear \undefined \def \citeauthoryear#1{#1}\fi
\ifx \endbibitem  \undefined \def \endbibitem {}\fi
\ifx \bconflocation  \undefined \def \bconflocation#1{#1}\fi
\ifx \arxivurl  \undefined \def \arxivurl#1{\textsf{#1}}\fi
\csname PreBibitemsHook\endcsname

\bibitem[\protect\citeauthoryear{Rao et~al.}{2021}]{rao}
\begin{barticle}
\bauthor{\bsnm{Rao}, \binits{A.}},
\bauthor{\bsnm{Barkley}, \binits{D.}},
\bauthor{\bsnm{Fran{\c{c}}a}, \binits{G.S.}},
\bauthor{\bsnm{Yanai}, \binits{I.}}:
\batitle{{Exploring tissue architecture using spatial transcriptomics}}.
\bjtitle{Nature}
\bvolume{596}(\bissue{7871}),
\bfpage{211}--\blpage{220}
(\byear{2021})
\end{barticle}
\endbibitem

\bibitem[\protect\citeauthoryear{St{\aa}hl et~al.}{2016}]{stahl}
\begin{barticle}
\bauthor{\bsnm{St{\aa}hl}, \binits{P.L.}},
\bauthor{\bsnm{Salm{\'{e}}n}, \binits{F.}},
\bauthor{\bsnm{Vickovic}, \binits{S.}},
\bauthor{\bsnm{Lundmark}, \binits{A.}},
\bauthor{\bsnm{Navarro}, \binits{J.F.}},
\bauthor{\bsnm{Magnusson}, \binits{J.}},
\bauthor{\bsnm{Giacomello}, \binits{S.}},
\bauthor{\bsnm{Asp}, \binits{M.}},
\bauthor{\bsnm{Westholm}, \binits{J.O.}},
\bauthor{\bsnm{Huss}, \binits{M.}},
\bauthor{\bsnm{Mollbrink}, \binits{A.}},
\bauthor{\bsnm{Linnarsson}, \binits{S.}},
\bauthor{\bsnm{Codeluppi}, \binits{S.}},
\bauthor{\bsnm{Borg}, \binits{{\AA}.}},
\bauthor{\bsnm{Pont{\'{e}}n}, \binits{F.}},
\bauthor{\bsnm{Costea}, \binits{P.I.}},
\bauthor{\bsnm{Sahl{\'{e}}n}, \binits{P.}},
\bauthor{\bsnm{Mulder}, \binits{J.}},
\bauthor{\bsnm{Bergmann}, \binits{O.}},
\bauthor{\bsnm{Lundeberg}, \binits{J.}},
\bauthor{\bsnm{Fris{\'{e}}n}, \binits{J.}}:
\batitle{{Visualization and analysis of gene expression in tissue sections by
  spatial transcriptomics}}.
\bjtitle{Science}
\bvolume{353}(\bissue{6294}),
\bfpage{78}--\blpage{82}
(\byear{2016})
\doiurl{10.1126/science.aaf2403}
\end{barticle}
\endbibitem

\bibitem[\protect\citeauthoryear{Dries et~al.}{2021}]{giotto}
\begin{barticle}
\bauthor{\bsnm{Dries}, \binits{R.}},
\bauthor{\bsnm{Zhu}, \binits{Q.}},
\bauthor{\bsnm{Dong}, \binits{R.}},
\bauthor{\bsnm{Eng}, \binits{C.-H.L.}},
\bauthor{\bsnm{Li}, \binits{H.}},
\bauthor{\bsnm{Liu}, \binits{K.}},
\bauthor{\bsnm{Fu}, \binits{Y.}},
\bauthor{\bsnm{Zhao}, \binits{T.}},
\bauthor{\bsnm{Sarkar}, \binits{A.}},
\bauthor{\bsnm{Bao}, \binits{F.}},
\bauthor{\bsnm{George}, \binits{R.E.}},
\bauthor{\bsnm{Pierson}, \binits{N.}},
\bauthor{\bsnm{Cai}, \binits{L.}},
\bauthor{\bsnm{Yuan}, \binits{G.-C.}}:
\batitle{{Giotto: a toolbox for integrative analysis and visualization of
  spatial expression data}}.
\bjtitle{Genome Biology}
\bvolume{22}(\bissue{1}),
\bfpage{78}
(\byear{2021})
\doiurl{10.1186/s13059-021-02286-2}
\end{barticle}
\endbibitem

\bibitem[\protect\citeauthoryear{Palla et~al.}{2022}]{squidpy}
\begin{barticle}
\bauthor{\bsnm{Palla}, \binits{G.}},
\bauthor{\bsnm{Spitzer}, \binits{H.}},
\bauthor{\bsnm{Klein}, \binits{M.}},
\bauthor{\bsnm{Fischer}, \binits{D.}},
\bauthor{\bsnm{Schaar}, \binits{A.C.}},
\bauthor{\bsnm{Kuemmerle}, \binits{L.B.}},
\bauthor{\bsnm{Rybakov}, \binits{S.}},
\bauthor{\bsnm{Ibarra}, \binits{I.L.}},
\bauthor{\bsnm{Holmberg}, \binits{O.}},
\bauthor{\bsnm{Virshup}, \binits{I.}},
\bauthor{\bsnm{Lotfollahi}, \binits{M.}},
\bauthor{\bsnm{Richter}, \binits{S.}},
\bauthor{\bsnm{Theis}, \binits{F.J.}}:
\batitle{{Squidpy: a scalable framework for spatial omics analysis}}.
\bjtitle{Nature Methods}
\bvolume{19}(\bissue{2}),
\bfpage{171}--\blpage{178}
(\byear{2022})
\doiurl{10.1038/s41592-021-01358-2}
\end{barticle}
\endbibitem

\bibitem[\protect\citeauthoryear{Wu et~al.}{2025}]{outlierautoencoder}
\begin{barticle}
\bauthor{\bsnm{Wu}, \binits{D.}},
\bauthor{\bsnm{Hu}, \binits{Y.}},
\bauthor{\bsnm{Liu}, \binits{K.}},
\bauthor{\bsnm{Li}, \binits{J.}},
\bauthor{\bsnm{Wang}, \binits{X.}},
\bauthor{\bsnm{Deng}, \binits{S.}},
\bauthor{\bsnm{Zheng}, \binits{N.}},
\bauthor{\bsnm{Luo}, \binits{X.}}:
\batitle{{An outlier-resilient autoencoder for representing high-dimensional
  and incomplete data}}.
\bjtitle{IEEE Transactions on Emerging Topics in Computational Intelligence}
\bvolume{9}(\bissue{2}),
\bfpage{1379}--\blpage{1391}
(\byear{2025})
\doiurl{10.1109/tetci.2024.3437370}
\end{barticle}
\endbibitem

\bibitem[\protect\citeauthoryear{Wu et~al.}{2024a}]{predictionsamplinglf}
\begin{barticle}
\bauthor{\bsnm{Wu}, \binits{D.}},
\bauthor{\bsnm{Luo}, \binits{X.}},
\bauthor{\bsnm{He}, \binits{Y.}},
\bauthor{\bsnm{Zhou}, \binits{M.}}:
\batitle{{A prediction-sampling-based multilayer-structured latent factor model
  for accurate representation to high-dimensional and sparse data}}.
\bjtitle{IEEE Transactions on Neural Networks and Learning Systems}
\bvolume{35}(\bissue{3}),
\bfpage{3845}--\blpage{3858}
(\byear{2024})
\doiurl{10.1109/tnnls.2022.3200009}
\end{barticle}
\endbibitem

\bibitem[\protect\citeauthoryear{Wu et~al.}{2024b}]{multimetriclf}
\begin{barticle}
\bauthor{\bsnm{Wu}, \binits{D.}},
\bauthor{\bsnm{Zhang}, \binits{P.}},
\bauthor{\bsnm{He}, \binits{Y.}},
\bauthor{\bsnm{Luo}, \binits{X.}}:
\batitle{{MMLF: multi-metric latent feature analysis for high-dimensional and
  incomplete data}}.
\bjtitle{IEEE Transactions on Services Computing}
\bvolume{17}(\bissue{2}),
\bfpage{575}--\blpage{588}
(\byear{2024})
\doiurl{10.1109/tsc.2023.3331570}
\end{barticle}
\endbibitem

\bibitem[\protect\citeauthoryear{Wu and Luo}{2021}]{robustsparself}
\begin{barticle}
\bauthor{\bsnm{Wu}, \binits{D.}},
\bauthor{\bsnm{Luo}, \binits{X.}}:
\batitle{{Robust latent factor analysis for precise representation of
  high-dimensional and sparse data}}.
\bjtitle{IEEE/CAA Journal of Automatica Sinica}
\bvolume{8}(\bissue{4}),
\bfpage{796}--\blpage{805}
(\byear{2021})
\doiurl{10.1109/jas.2020.1003533}
\end{barticle}
\endbibitem

\bibitem[\protect\citeauthoryear{Luo et~al.}{2020}]{nonnegativemissingdata}
\begin{barticle}
\bauthor{\bsnm{Luo}, \binits{X.}},
\bauthor{\bsnm{Zhou}, \binits{M.}},
\bauthor{\bsnm{Li}, \binits{S.}},
\bauthor{\bsnm{Hu}, \binits{L.}},
\bauthor{\bsnm{Shang}, \binits{M.}}:
\batitle{{Non-negativity constrained missing data estimation for
  high-dimensional and sparse matrices from industrial applications}}.
\bjtitle{IEEE Transactions on Cybernetics}
\bvolume{50}(\bissue{5}),
\bfpage{1844}--\blpage{1855}
(\byear{2020})
\doiurl{10.1109/tcyb.2019.2894283}
\end{barticle}
\endbibitem

\bibitem[\protect\citeauthoryear{Zhao et~al.}{2021}]{bayesspace}
\begin{barticle}
\bauthor{\bsnm{Zhao}, \binits{E.}},
\bauthor{\bsnm{Stone}, \binits{M.R.}},
\bauthor{\bsnm{Ren}, \binits{X.}},
\bauthor{\bsnm{Guenthoer}, \binits{J.}},
\bauthor{\bsnm{Smythe}, \binits{K.S.}},
\bauthor{\bsnm{Pulliam}, \binits{T.}},
\bauthor{\bsnm{Williams}, \binits{S.R.}},
\bauthor{\bsnm{Uytingco}, \binits{C.R.}},
\bauthor{\bsnm{Taylor}, \binits{S.E.B.}},
\bauthor{\bsnm{Nghiem}, \binits{P.}},
\bauthor{\bsnm{Bielas}, \binits{J.H.}},
\bauthor{\bsnm{Gottardo}, \binits{R.}}:
\batitle{{Spatial transcriptomics at subspot resolution with BayesSpace}}.
\bjtitle{Nature Biotechnology}
\bvolume{39}(\bissue{11}),
\bfpage{1375}--\blpage{1384}
(\byear{2021})
\doiurl{10.1038/s41587-021-00935-2}
\end{barticle}
\endbibitem

\bibitem[\protect\citeauthoryear{Shang and Zhou}{2022}]{spatialpca}
\begin{barticle}
\bauthor{\bsnm{Shang}, \binits{L.}},
\bauthor{\bsnm{Zhou}, \binits{X.}}:
\batitle{{Spatially aware dimension reduction for spatial transcriptomics}}.
\bjtitle{Nature Communications}
\bvolume{13}(\bissue{1}),
\bfpage{7203}
(\byear{2022})
\doiurl{10.1038/s41467-022-34879-1}
\end{barticle}
\endbibitem

\bibitem[\protect\citeauthoryear{Singhal et~al.}{2024}]{banksy}
\begin{barticle}
\bauthor{\bsnm{Singhal}, \binits{V.}},
\bauthor{\bsnm{Chou}, \binits{N.}},
\bauthor{\bsnm{Lee}, \binits{J.}},
\bauthor{\bsnm{Yue}, \binits{Y.}},
\bauthor{\bsnm{Liu}, \binits{J.}},
\bauthor{\bsnm{Chock}, \binits{W.K.}},
\bauthor{\bsnm{Lin}, \binits{L.}},
\bauthor{\bsnm{Chang}, \binits{Y.-C.}},
\bauthor{\bsnm{Teo}, \binits{E.M.L.}},
\bauthor{\bsnm{Aow}, \binits{J.}},
\bauthor{\bsnm{Lee}, \binits{H.K.}},
\bauthor{\bsnm{Chen}, \binits{K.H.}},
\bauthor{\bsnm{Prabhakar}, \binits{S.}}:
\batitle{{BANKSY unifies cell typing and tissue domain segmentation for
  scalable spatial omics data analysis}}.
\bjtitle{Nature Genetics}
\bvolume{56}(\bissue{3}),
\bfpage{431}--\blpage{441}
(\byear{2024})
\doiurl{10.1038/s41588-024-01664-3}
\end{barticle}
\endbibitem

\bibitem[\protect\citeauthoryear{Hu et~al.}{2021}]{spagcn}
\begin{barticle}
\bauthor{\bsnm{Hu}, \binits{J.}},
\bauthor{\bsnm{Li}, \binits{X.}},
\bauthor{\bsnm{Coleman}, \binits{K.}},
\bauthor{\bsnm{Schroeder}, \binits{A.}},
\bauthor{\bsnm{Ma}, \binits{N.}},
\bauthor{\bsnm{Irwin}, \binits{D.J.}},
\bauthor{\bsnm{Lee}, \binits{E.B.}},
\bauthor{\bsnm{Shinohara}, \binits{R.T.}},
\bauthor{\bsnm{Li}, \binits{M.}}:
\batitle{{SpaGCN: integrating gene expression, spatial location and histology
  to identify spatial domains and spatially variable genes by graph
  convolutional network}}.
\bjtitle{Nature Methods}
\bvolume{18}(\bissue{11}),
\bfpage{1342}--\blpage{1351}
(\byear{2021})
\doiurl{10.1038/s41592-021-01255-8}
\end{barticle}
\endbibitem

\bibitem[\protect\citeauthoryear{Dong and Zhang}{2022}]{stagate}
\begin{barticle}
\bauthor{\bsnm{Dong}, \binits{K.}},
\bauthor{\bsnm{Zhang}, \binits{S.}}:
\batitle{{Deciphering spatial domains from spatially resolved transcriptomics
  with an adaptive graph attention auto-encoder}}.
\bjtitle{Nature Communications}
\bvolume{13}(\bissue{1}),
\bfpage{1739}
(\byear{2022})
\doiurl{10.1038/s41467-022-29439-6}
\end{barticle}
\endbibitem

\bibitem[\protect\citeauthoryear{Xu et~al.}{2022}]{deepst}
\begin{barticle}
\bauthor{\bsnm{Xu}, \binits{C.}},
\bauthor{\bsnm{Jin}, \binits{X.}},
\bauthor{\bsnm{Wei}, \binits{S.}},
\bauthor{\bsnm{Wang}, \binits{P.}},
\bauthor{\bsnm{Luo}, \binits{M.}},
\bauthor{\bsnm{Xu}, \binits{Z.}},
\bauthor{\bsnm{Yang}, \binits{W.}},
\bauthor{\bsnm{Cai}, \binits{Y.}},
\bauthor{\bsnm{Xiao}, \binits{L.}},
\bauthor{\bsnm{Lin}, \binits{X.}},
\bauthor{\bsnm{Liu}, \binits{H.}},
\bauthor{\bsnm{Cheng}, \binits{R.}},
\bauthor{\bsnm{Pang}, \binits{F.}},
\bauthor{\bsnm{Chen}, \binits{R.}},
\bauthor{\bsnm{Su}, \binits{X.}},
\bauthor{\bsnm{Hu}, \binits{Y.}},
\bauthor{\bsnm{Wang}, \binits{G.}},
\bauthor{\bsnm{Jiang}, \binits{Q.}}:
\batitle{{DeepST: identifying spatial domains in spatial transcriptomics by
  deep learning}}.
\bjtitle{Nucleic Acids Research}
\bvolume{50}(\bissue{22}),
\bfpage{131}
(\byear{2022})
\doiurl{10.1093/nar/gkac901}
\end{barticle}
\endbibitem

\bibitem[\protect\citeauthoryear{Long et~al.}{2023}]{graphst}
\begin{barticle}
\bauthor{\bsnm{Long}, \binits{Y.}},
\bauthor{\bsnm{Ang}, \binits{K.S.}},
\bauthor{\bsnm{Li}, \binits{M.}},
\bauthor{\bsnm{Chong}, \binits{K.L.K.}},
\bauthor{\bsnm{Sethi}, \binits{R.}},
\bauthor{\bsnm{Zhong}, \binits{C.}},
\bauthor{\bsnm{Xu}, \binits{H.}},
\bauthor{\bsnm{Ong}, \binits{Z.}},
\bauthor{\bsnm{Sachaphibulkij}, \binits{K.}},
\bauthor{\bsnm{Chen}, \binits{A.}},
\bauthor{\bsnm{Zeng}, \binits{L.}},
\bauthor{\bsnm{Fu}, \binits{H.}},
\bauthor{\bsnm{Wu}, \binits{M.}},
\bauthor{\bsnm{Lim}, \binits{L.H.K.}},
\bauthor{\bsnm{Liu}, \binits{L.}},
\bauthor{\bsnm{Chen}, \binits{J.}}:
\batitle{{Spatially informed clustering, integration, and deconvolution of
  spatial transcriptomics with GraphST}}.
\bjtitle{Nature Communications}
\bvolume{14}(\bissue{1}),
\bfpage{1155}
(\byear{2023})
\doiurl{10.1038/s41467-023-36796-3}
\end{barticle}
\endbibitem

\bibitem[\protect\citeauthoryear{Ren et~al.}{2022}]{spaceflow}
\begin{barticle}
\bauthor{\bsnm{Ren}, \binits{H.}},
\bauthor{\bsnm{Walker}, \binits{B.L.}},
\bauthor{\bsnm{Cang}, \binits{Z.}},
\bauthor{\bsnm{Nie}, \binits{Q.}}:
\batitle{{Identifying multicellular spatiotemporal organization of cells with
  SpaceFlow}}.
\bjtitle{Nature Communications}
\bvolume{13}(\bissue{1}),
\bfpage{4076}
(\byear{2022})
\doiurl{10.1038/s41467-022-31739-w}
\end{barticle}
\endbibitem

\bibitem[\protect\citeauthoryear{Wang et~al.}{2023}]{mgcn}
\begin{barticle}
\bauthor{\bsnm{Wang}, \binits{B.}},
\bauthor{\bsnm{Luo}, \binits{J.}},
\bauthor{\bsnm{Liu}, \binits{Y.}},
\bauthor{\bsnm{Shi}, \binits{W.}},
\bauthor{\bsnm{Xiong}, \binits{Z.}},
\bauthor{\bsnm{Shen}, \binits{C.}},
\bauthor{\bsnm{Long}, \binits{Y.}}:
\batitle{{Spatial-MGCN: A novel multi-view graph convolutional network for
  identifying spatial domains with attention mechanism}}.
\bjtitle{Briefings in Bioinformatics}
\bvolume{24}(\bissue{5}),
\bfpage{262}
(\byear{2023})
\end{barticle}
\endbibitem

\bibitem[\protect\citeauthoryear{Chen et~al.}{2024}]{sdgnn}
\begin{barticle}
\bauthor{\bsnm{Chen}, \binits{J.}},
\bauthor{\bsnm{Yuan}, \binits{Y.}},
\bauthor{\bsnm{Luo}, \binits{X.}}:
\batitle{{SDGNN: Symmetry-preserving dual-stream graph neural networks}}.
\bjtitle{IEEE/CAA Journal of Automatica Sinica}
\bvolume{11}(\bissue{7}),
\bfpage{1717}--\blpage{1719}
(\byear{2024})
\end{barticle}
\endbibitem

\bibitem[\protect\citeauthoryear{Luo et~al.}{2023}]{symnnlfa}
\begin{barticle}
\bauthor{\bsnm{Luo}, \binits{X.}},
\bauthor{\bsnm{Zhong}, \binits{Y.}},
\bauthor{\bsnm{Wang}, \binits{Z.}},
\bauthor{\bsnm{Li}, \binits{M.}}:
\batitle{{An alternating-direction-method of multipliers-incorporated approach
  to symmetric non-negative latent factor analysis}}.
\bjtitle{IEEE Transactions on Neural Networks and Learning Systems}
\bvolume{34}(\bissue{8}),
\bfpage{4826}--\blpage{4840}
(\byear{2023})
\end{barticle}
\endbibitem

\bibitem[\protect\citeauthoryear{Bi et~al.}{2023}]{twostream}
\begin{barticle}
\bauthor{\bsnm{Bi}, \binits{F.}},
\bauthor{\bsnm{He}, \binits{T.}},
\bauthor{\bsnm{Xie}, \binits{Y.}},
\bauthor{\bsnm{Luo}, \binits{X.}}:
\batitle{{Two-stream graph convolutional network-incorporated latent feature
  analysis}}.
\bjtitle{IEEE Transactions on Services Computing}
\bvolume{16}(\bissue{4}),
\bfpage{3027}--\blpage{3042}
(\byear{2023})
\end{barticle}
\endbibitem

\bibitem[\protect\citeauthoryear{Wu et~al.}{2023}]{graphlatent}
\begin{barticle}
\bauthor{\bsnm{Wu}, \binits{D.}},
\bauthor{\bsnm{He}, \binits{Y.}},
\bauthor{\bsnm{Luo}, \binits{X.}}:
\batitle{{A graph-incorporated latent factor analysis model for
  high-dimensional and sparse data}}.
\bjtitle{IEEE Transactions on Emerging Topics in Computing}
\bvolume{11}(\bissue{4}),
\bfpage{907}--\blpage{917}
(\byear{2023})
\doiurl{10.1109/TETC.2023.3292866}
\end{barticle}
\endbibitem

\bibitem[\protect\citeauthoryear{Luo et~al.}{2023}]{neulft}
\begin{barticle}
\bauthor{\bsnm{Luo}, \binits{X.}},
\bauthor{\bsnm{Wu}, \binits{H.}},
\bauthor{\bsnm{Li}, \binits{Z.}}:
\batitle{{NeuLFT: A novel approach to nonlinear canonical polyadic
  decomposition on high-dimensional incomplete tensors}}.
\bjtitle{IEEE Transactions on Knowledge and Data Engineering}
\bvolume{35}(\bissue{6}),
\bfpage{6148}--\blpage{6166}
(\byear{2023})
\end{barticle}
\endbibitem

\bibitem[\protect\citeauthoryear{Luo et~al.}{2021}]{depthnlft}
\begin{barticle}
\bauthor{\bsnm{Luo}, \binits{X.}},
\bauthor{\bsnm{Chen}, \binits{M.}},
\bauthor{\bsnm{Wu}, \binits{H.}},
\bauthor{\bsnm{Liu}, \binits{Z.}},
\bauthor{\bsnm{Yuan}, \binits{H.}},
\bauthor{\bsnm{Zhou}, \binits{M.}}:
\batitle{{Adjusting learning depth in nonnegative latent factorization of
  tensors for accurately modeling temporal patterns in dynamic QoS data}}.
\bjtitle{IEEE Transactions on Automation Science and Engineering}
\bvolume{18}(\bissue{4}),
\bfpage{2142}--\blpage{2155}
(\byear{2021})
\end{barticle}
\endbibitem

\bibitem[\protect\citeauthoryear{Zhu et~al.}{2024}]{mafn}
\begin{barticle}
\bauthor{\bsnm{Zhu}, \binits{Y.}},
\bauthor{\bsnm{He}, \binits{X.}},
\bauthor{\bsnm{Tang}, \binits{C.}},
\bauthor{\bsnm{Liu}, \binits{X.}},
\bauthor{\bsnm{Liu}, \binits{Y.}},
\bauthor{\bsnm{He}, \binits{K.}}:
\batitle{{Multi-view adaptive fusion network for spatially resolved
  transcriptomics data clustering}}.
\bjtitle{IEEE Transactions on Knowledge and Data Engineering}
\bvolume{36}(\bissue{12}),
\bfpage{8889}--\blpage{8900}
(\byear{2024})
\doiurl{10.1109/TKDE.2024.3450333}
\end{barticle}
\endbibitem

\bibitem[\protect\citeauthoryear{Bi et~al.}{2023}]{proxadmm}
\begin{barticle}
\bauthor{\bsnm{Bi}, \binits{F.}},
\bauthor{\bsnm{Luo}, \binits{X.}},
\bauthor{\bsnm{Shen}, \binits{B.}},
\bauthor{\bsnm{Dong}, \binits{H.}},
\bauthor{\bsnm{Wang}, \binits{Z.}}:
\batitle{{Proximal alternating-direction-method-of-multipliers-incorporated
  nonnegative latent factor analysis}}.
\bjtitle{IEEE/CAA Journal of Automatica Sinica}
\bvolume{10}(\bissue{6}),
\bfpage{1388}--\blpage{1406}
(\byear{2023})
\end{barticle}
\endbibitem

\bibitem[\protect\citeauthoryear{Liu et~al.}{2023}]{highorder}
\begin{barticle}
\bauthor{\bsnm{Liu}, \binits{Z.}},
\bauthor{\bsnm{Yi}, \binits{Y.}},
\bauthor{\bsnm{Luo}, \binits{X.}}:
\batitle{{A high-order proximity-incorporated nonnegative matrix
  factorization-based community detector}}.
\bjtitle{IEEE Transactions on Emerging Topics in Computational Intelligence}
\bvolume{7}(\bissue{3}),
\bfpage{700}--\blpage{714}
(\byear{2023})
\end{barticle}
\endbibitem

\bibitem[\protect\citeauthoryear{Luo et~al.}{2022}]{communitynmf}
\begin{barticle}
\bauthor{\bsnm{Luo}, \binits{X.}},
\bauthor{\bsnm{Liu}, \binits{Z.}},
\bauthor{\bsnm{Jin}, \binits{L.}},
\bauthor{\bsnm{Zhou}, \binits{Y.}},
\bauthor{\bsnm{Zhou}, \binits{M.}}:
\batitle{{Symmetric non-negative matrix factorization-based community detection
  models and their convergence analysis}}.
\bjtitle{IEEE Transactions on Neural Networks and Learning Systems}
\bvolume{33}(\bissue{3}),
\bfpage{1203}--\blpage{1215}
(\byear{2022})
\end{barticle}
\endbibitem

\bibitem[\protect\citeauthoryear{Hu et~al.}{2023}]{fcanmopso}
\begin{barticle}
\bauthor{\bsnm{Hu}, \binits{L.}},
\bauthor{\bsnm{Yang}, \binits{Y.}},
\bauthor{\bsnm{Tang}, \binits{Z.}},
\bauthor{\bsnm{He}, \binits{Y.}},
\bauthor{\bsnm{Luo}, \binits{X.}}:
\batitle{{FCAN-MOPSO: An improved fuzzy-based graph clustering algorithm for
  complex networks with multi-objective particle swarm optimization}}.
\bjtitle{IEEE Transactions on Fuzzy Systems}
\bvolume{31}(\bissue{10}),
\bfpage{3470}--\blpage{3484}
(\byear{2023})
\end{barticle}
\endbibitem

\bibitem[\protect\citeauthoryear{Mei et~al.}{2024}]{mei2024dual}
\begin{barticle}
\bauthor{\bsnm{Mei}, \binits{J.}},
\bauthor{\bsnm{Li}, \binits{X.}},
\bauthor{\bsnm{Mo}, \binits{Y.}}:
\batitle{{Dual semi-supervised hypergraph regular multi-view NMF with anchor
  graph embedding}}.
\bjtitle{Knowledge-Based Systems}
\bvolume{305},
\bfpage{112662}
(\byear{2024})
\end{barticle}
\endbibitem

\bibitem[\protect\citeauthoryear{Mo et~al.}{2024}]{mo2024semi}
\begin{barticle}
\bauthor{\bsnm{Mo}, \binits{Y.}},
\bauthor{\bsnm{Li}, \binits{X.}},
\bauthor{\bsnm{Mei}, \binits{J.}}:
\batitle{{Semi-supervised nonnegative matrix factorization with label
  propagation and constraint propagation}}.
\bjtitle{Engineering Applications of Artificial Intelligence}
\bvolume{133},
\bfpage{108196}
(\byear{2024})
\end{barticle}
\endbibitem

\bibitem[\protect\citeauthoryear{Li et~al.}{2025}]{li2025semi}
\begin{barticle}
\bauthor{\bsnm{Li}, \binits{X.}},
\bauthor{\bsnm{Mei}, \binits{J.}},
\bauthor{\bsnm{Mo}, \binits{Y.}}:
\batitle{{Semi-supervised structured nonnegative matrix factorization for
  anchor graph embedding}}.
\bjtitle{Neurocomputing}
\bvolume{639},
\bfpage{130222}
(\byear{2025})
\end{barticle}
\endbibitem

\bibitem[\protect\citeauthoryear{Lin and Luo}{2026}]{pagerankgcn}
\begin{barticle}
\bauthor{\bsnm{Lin}, \binits{L.}},
\bauthor{\bsnm{Luo}, \binits{X.}}:
\batitle{{Dual channel graph convolutional networks via personalized
  PageRank}}.
\bjtitle{IEEE/CAA Journal of Automatica Sinica}
\bvolume{13}(\bissue{1}),
\bfpage{221}--\blpage{223}
(\byear{2026})
\doiurl{10.1109/jas.2025.125492}
\end{barticle}
\endbibitem

\bibitem[\protect\citeauthoryear{Wang et~al.}{2026}]{timefreqgcn}
\begin{barticle}
\bauthor{\bsnm{Wang}, \binits{L.}},
\bauthor{\bsnm{Yuan}, \binits{Y.}},
\bauthor{\bsnm{Luo}, \binits{X.}}:
\batitle{{Advanced high-order graph convolutional networks with assorted
  time-frequency transforms}}.
\bjtitle{IEEE/CAA Journal of Automatica Sinica}
\bvolume{13}(\bissue{2}),
\bfpage{394}--\blpage{408}
(\byear{2026})
\doiurl{10.1109/jas.2025.125429}
\end{barticle}
\endbibitem

\bibitem[\protect\citeauthoryear{Han et~al.}{2025}]{sgddyg}
\begin{bchapter}
\bauthor{\bsnm{Han}, \binits{M.}},
\bauthor{\bsnm{Wang}, \binits{L.}},
\bauthor{\bsnm{Yuan}, \binits{Y.}},
\bauthor{\bsnm{Luo}, \binits{X.}}:
\bctitle{{SGD-DyG: self-reliant global dependency apprehending on dynamic
  graphs}}.
In: \bbtitle{Proceedings of the 31st ACM SIGKDD Conference on Knowledge
  Discovery and Data Mining V. 2},
pp. \bfpage{802}--\blpage{813}.
\bpublisher{ACM}, \blocation{???}
(\byear{2025}).
\doiurl{10.1145/3711896.3737126}
\end{bchapter}
\endbibitem

\bibitem[\protect\citeauthoryear{Chen et~al.}{2023}]{mnl}
\begin{barticle}
\bauthor{\bsnm{Chen}, \binits{M.}},
\bauthor{\bsnm{He}, \binits{C.}},
\bauthor{\bsnm{Luo}, \binits{X.}}:
\batitle{{MNL: A highly-efficient model for large-scale dynamic weighted
  directed network representation}}.
\bjtitle{IEEE Transactions on Big Data}
\bvolume{9}(\bissue{3}),
\bfpage{889}--\blpage{903}
(\byear{2023})
\end{barticle}
\endbibitem

\bibitem[\protect\citeauthoryear{Luo et~al.}{2022}]{weightedgraph}
\begin{barticle}
\bauthor{\bsnm{Luo}, \binits{X.}},
\bauthor{\bsnm{Wu}, \binits{H.}},
\bauthor{\bsnm{Wang}, \binits{Z.}},
\bauthor{\bsnm{Wang}, \binits{J.}},
\bauthor{\bsnm{Meng}, \binits{D.}}:
\batitle{{A novel approach to large-scale dynamically weighted directed network
  representation}}.
\bjtitle{IEEE Transactions on Pattern Analysis and Machine Intelligence}
\bvolume{44}(\bissue{12}),
\bfpage{9756}--\blpage{9773}
(\byear{2022})
\end{barticle}
\endbibitem

\bibitem[\protect\citeauthoryear{Li et~al.}{2023}]{secondnmf}
\begin{barticle}
\bauthor{\bsnm{Li}, \binits{W.}},
\bauthor{\bsnm{Wang}, \binits{R.}},
\bauthor{\bsnm{Luo}, \binits{X.}},
\bauthor{\bsnm{Zhou}, \binits{M.}}:
\batitle{{A second-order symmetric non-negative latent factor model for
  undirected weighted network representation}}.
\bjtitle{IEEE Transactions on Network Science and Engineering}
\bvolume{10}(\bissue{2}),
\bfpage{606}--\blpage{618}
(\byear{2023})
\doiurl{10.1109/TNSE.2022.3206802}
\end{barticle}
\endbibitem

\bibitem[\protect\citeauthoryear{Wu et~al.}{2025}]{robustspatiotemporallf}
\begin{barticle}
\bauthor{\bsnm{Wu}, \binits{D.}},
\bauthor{\bsnm{Li}, \binits{Z.}},
\bauthor{\bsnm{Yu}, \binits{Z.}},
\bauthor{\bsnm{He}, \binits{Y.}},
\bauthor{\bsnm{Luo}, \binits{X.}}:
\batitle{{Robust low-rank latent feature analysis for spatiotemporal signal
  recovery}}.
\bjtitle{IEEE Transactions on Neural Networks and Learning Systems}
\bvolume{36}(\bissue{2}),
\bfpage{2829}--\blpage{2842}
(\byear{2025})
\doiurl{10.1109/tnnls.2023.3339786}
\end{barticle}
\endbibitem

\bibitem[\protect\citeauthoryear{Chen et~al.}{2025}]{temporalconstrainttensor}
\begin{barticle}
\bauthor{\bsnm{Chen}, \binits{H.}},
\bauthor{\bsnm{Lin}, \binits{M.}},
\bauthor{\bsnm{Zhao}, \binits{L.}},
\bauthor{\bsnm{Xu}, \binits{Z.}},
\bauthor{\bsnm{Luo}, \binits{X.}}:
\batitle{{Fourth-order dimension preserved tensor completion with temporal
  constraint for missing traffic data imputation}}.
\bjtitle{IEEE Transactions on Intelligent Transportation Systems}
\bvolume{26}(\bissue{5}),
\bfpage{6734}--\blpage{6748}
(\byear{2025})
\doiurl{10.1109/tits.2025.3531221}
\end{barticle}
\endbibitem

\bibitem[\protect\citeauthoryear{Yang
  et~al.}{2025}]{temporalregularizedtraffic}
\begin{barticle}
\bauthor{\bsnm{Yang}, \binits{H.}},
\bauthor{\bsnm{Lin}, \binits{M.}},
\bauthor{\bsnm{Chen}, \binits{H.}},
\bauthor{\bsnm{Luo}, \binits{X.}},
\bauthor{\bsnm{Xu}, \binits{Z.}}:
\batitle{{Latent factor analysis model with temporal regularized constraint for
  road traffic data imputation}}.
\bjtitle{IEEE Transactions on Intelligent Transportation Systems}
\bvolume{26}(\bissue{1}),
\bfpage{724}--\blpage{741}
(\byear{2025})
\doiurl{10.1109/tits.2024.3486529}
\end{barticle}
\endbibitem

\bibitem[\protect\citeauthoryear{Qin et~al.}{2022}]{visualtensorcompletion}
\begin{barticle}
\bauthor{\bsnm{Qin}, \binits{W.}},
\bauthor{\bsnm{Wang}, \binits{H.}},
\bauthor{\bsnm{Zhang}, \binits{F.}},
\bauthor{\bsnm{Wang}, \binits{J.}},
\bauthor{\bsnm{Luo}, \binits{X.}},
\bauthor{\bsnm{Huang}, \binits{T.}}:
\batitle{{Low-rank high-order tensor completion with applications in visual
  data}}.
\bjtitle{IEEE Transactions on Image Processing}
\bvolume{31},
\bfpage{2433}--\blpage{2448}
(\byear{2022})
\doiurl{10.1109/tip.2022.3155949}
\end{barticle}
\endbibitem

\bibitem[\protect\citeauthoryear{Chang et~al.}{2024}]{spagft}
\begin{barticle}
\bauthor{\bsnm{Chang}, \binits{Y.}},
\bauthor{\bsnm{Liu}, \binits{J.}},
\bauthor{\bsnm{Jiang}, \binits{Y.}},
\bauthor{\bsnm{Ma}, \binits{A.}},
\bauthor{\bsnm{Yeo}, \binits{Y.Y.}},
\bauthor{\bsnm{Guo}, \binits{Q.}},
\bauthor{\bsnm{McNutt}, \binits{M.}},
\bauthor{\bsnm{Krull}, \binits{J.E.}},
\bauthor{\bsnm{Rodig}, \binits{S.J.}},
\bauthor{\bsnm{Barouch}, \binits{D.H.}},
\bauthor{\bsnm{Nolan}, \binits{G.P.}},
\bauthor{\bsnm{Xu}, \binits{D.}},
\bauthor{\bsnm{Jiang}, \binits{S.}},
\bauthor{\bsnm{Li}, \binits{Z.}},
\bauthor{\bsnm{Liu}, \binits{B.}},
\bauthor{\bsnm{Ma}, \binits{Q.}}:
\batitle{{Graph Fourier transform for spatial omics representation and analyses
  of complex organs}}.
\bjtitle{Nature Communications}
\bvolume{15}(\bissue{1}),
\bfpage{7467}
(\byear{2024})
\doiurl{10.1038/s41467-024-51590-5}
\end{barticle}
\endbibitem

\bibitem[\protect\citeauthoryear{Zhang et~al.}{2026}]{pvtransformer}
\begin{barticle}
\bauthor{\bsnm{Zhang}, \binits{Y.}},
\bauthor{\bsnm{Lv}, \binits{Z.}},
\bauthor{\bsnm{Yuan}, \binits{Y.}}:
\batitle{{A cross-variable spectral coherence-enhanced transformer for
  high-precision photovoltaic power forecasting}}.
\bjtitle{Neurocomputing}
\bvolume{702},
\bfpage{134702}
(\byear{2026})
\end{barticle}
\endbibitem

\bibitem[\protect\citeauthoryear{Lv et~al.}{2025}]{batteryssm}
\begin{barticle}
\bauthor{\bsnm{Lv}, \binits{Z.}},
\bauthor{\bsnm{Song}, \binits{Y.}},
\bauthor{\bsnm{Xue}, \binits{Y.}},
\bauthor{\bsnm{Xu}, \binits{S.}},
\bauthor{\bsnm{He}, \binits{C.}},
\bauthor{\bsnm{Xu}, \binits{L.}}:
\batitle{{State estimation of lithium-ion batteries with state space model}}.
\bjtitle{Engineering Applications of Artificial Intelligence}
\bvolume{159},
\bfpage{111463}
(\byear{2025})
\end{barticle}
\endbibitem

\bibitem[\protect\citeauthoryear{Lv et~al.}{2024}]{batteryrul}
\begin{barticle}
\bauthor{\bsnm{Lv}, \binits{Z.}},
\bauthor{\bsnm{Song}, \binits{Y.}},
\bauthor{\bsnm{He}, \binits{C.}},
\bauthor{\bsnm{Xu}, \binits{L.}}:
\batitle{{Remaining useful life prediction for lithium-ion batteries
  incorporating spatio-temporal information}}.
\bjtitle{Journal of Energy Storage}
\bvolume{88},
\bfpage{111626}
(\byear{2024})
\end{barticle}
\endbibitem

\bibitem[\protect\citeauthoryear{Sun et~al.}{2025}]{deepgft}
\begin{barticle}
\bauthor{\bsnm{Sun}, \binits{S.}},
\bauthor{\bsnm{Liu}, \binits{J.}},
\bauthor{\bsnm{Li}, \binits{G.}},
\bauthor{\bsnm{Liu}, \binits{B.}}:
\batitle{{DeepGFT: Identifying spatial domains in spatial transcriptomics of
  complex and 3D tissue using deep learning and graph Fourier transform}}.
\bjtitle{Genome Biology}
\bvolume{26}(\bissue{1}),
\bfpage{153}
(\byear{2025})
\end{barticle}
\endbibitem

\bibitem[\protect\citeauthoryear{Liu et~al.}{2024}]{biregularizedcommunitynmf}
\begin{barticle}
\bauthor{\bsnm{Liu}, \binits{Z.}},
\bauthor{\bsnm{Luo}, \binits{X.}},
\bauthor{\bsnm{Zhou}, \binits{M.}}:
\batitle{{Symmetry and graph bi-regularized non-negative matrix factorization
  for precise community detection}}.
\bjtitle{IEEE Transactions on Automation Science and Engineering}
\bvolume{21}(\bissue{2}),
\bfpage{1406}--\blpage{1420}
(\byear{2024})
\doiurl{10.1109/tase.2023.3240335}
\end{barticle}
\endbibitem

\bibitem[\protect\citeauthoryear{Luo et~al.}{2021}]{pmicommunitynmf}
\begin{barticle}
\bauthor{\bsnm{Luo}, \binits{X.}},
\bauthor{\bsnm{Liu}, \binits{Z.}},
\bauthor{\bsnm{Shang}, \binits{M.}},
\bauthor{\bsnm{Lou}, \binits{J.}},
\bauthor{\bsnm{Zhou}, \binits{M.}}:
\batitle{{Highly-accurate community detection via pointwise mutual
  information-incorporated symmetric non-negative matrix factorization}}.
\bjtitle{IEEE Transactions on Network Science and Engineering}
\bvolume{8}(\bissue{1}),
\bfpage{463}--\blpage{476}
(\byear{2021})
\doiurl{10.1109/tnse.2020.3040407}
\end{barticle}
\endbibitem

\bibitem[\protect\citeauthoryear{Song et~al.}{2020}]{triplefactorgraph}
\begin{barticle}
\bauthor{\bsnm{Song}, \binits{Y.}},
\bauthor{\bsnm{Li}, \binits{M.}},
\bauthor{\bsnm{Luo}, \binits{X.}},
\bauthor{\bsnm{Yang}, \binits{G.}},
\bauthor{\bsnm{Wang}, \binits{C.}}:
\batitle{{Improved symmetric and nonnegative matrix factorization models for
  undirected, sparse and large-scaled networks: A triple factorization-based
  approach}}.
\bjtitle{IEEE Transactions on Industrial Informatics}
\bvolume{16}(\bissue{5}),
\bfpage{3006}--\blpage{3017}
(\byear{2020})
\doiurl{10.1109/tii.2019.2908958}
\end{barticle}
\endbibitem

\bibitem[\protect\citeauthoryear{Yang et~al.}{2025}]{fmvpci}
\begin{barticle}
\bauthor{\bsnm{Yang}, \binits{Y.}},
\bauthor{\bsnm{Hu}, \binits{L.}},
\bauthor{\bsnm{Li}, \binits{G.}},
\bauthor{\bsnm{Li}, \binits{D.}},
\bauthor{\bsnm{Hu}, \binits{P.}},
\bauthor{\bsnm{Luo}, \binits{X.}}:
\batitle{{FMvPCI: A multiview fusion neural network for identifying protein
  complex via fuzzy clustering}}.
\bjtitle{IEEE Transactions on Systems, Man, and Cybernetics: Systems}
\bvolume{55}(\bissue{9}),
\bfpage{6189}--\blpage{6202}
(\byear{2025})
\doiurl{10.1109/tsmc.2025.3578348}
\end{barticle}
\endbibitem

\bibitem[\protect\citeauthoryear{He
  et~al.}{2025}]{structurepreservingattention}
\begin{barticle}
\bauthor{\bsnm{He}, \binits{Z.}},
\bauthor{\bsnm{Lin}, \binits{M.}},
\bauthor{\bsnm{Luo}, \binits{X.}},
\bauthor{\bsnm{Xu}, \binits{Z.}}:
\batitle{{Structure-preserved self-attention for fusion image information in
  multiple color spaces}}.
\bjtitle{IEEE Transactions on Neural Networks and Learning Systems}
\bvolume{36}(\bissue{7}),
\bfpage{13021}--\blpage{13035}
(\byear{2025})
\doiurl{10.1109/tnnls.2024.3490800}
\end{barticle}
\endbibitem

\bibitem[\protect\citeauthoryear{Li et~al.}{2025}]{crossmodalityimagefusion}
\begin{barticle}
\bauthor{\bsnm{Li}, \binits{Q.}},
\bauthor{\bsnm{Song}, \binits{W.}},
\bauthor{\bsnm{Gao}, \binits{M.}},
\bauthor{\bsnm{Zhai}, \binits{W.}},
\bauthor{\bsnm{Zhou}, \binits{Q.}},
\bauthor{\bsnm{Huang}, \binits{Z.}}:
\batitle{{Towards text-refereed multi-modal image fusion by cross-modality
  interaction}}.
\bjtitle{Signal Processing}
\bvolume{237},
\bfpage{110073}
(\byear{2025})
\doiurl{10.1016/j.sigpro.2025.110073}
\end{barticle}
\endbibitem

\bibitem[\protect\citeauthoryear{Mao and Xiao}{2019}]{maocomplexnetwork}
\begin{barticle}
\bauthor{\bsnm{Mao}, \binits{S.}},
\bauthor{\bsnm{Xiao}, \binits{F.}}:
\batitle{{Time series forecasting based on complex network analysis}}.
\bjtitle{IEEE Access}
\bvolume{7},
\bfpage{40220}--\blpage{40229}
(\byear{2019})
\doiurl{10.1109/access.2019.2906268}
\end{barticle}
\endbibitem

\bibitem[\protect\citeauthoryear{Mao and Zeng}{2023}]{simvgnets}
\begin{barticle}
\bauthor{\bsnm{Mao}, \binits{S.}},
\bauthor{\bsnm{Zeng}, \binits{X.-J.}}:
\batitle{{SimVGNets: similarity-based visibility graph networks for carbon
  price forecasting}}.
\bjtitle{Expert Systems with Applications}
\bvolume{230},
\bfpage{120647}
(\byear{2023})
\doiurl{10.1016/j.eswa.2023.120647}
\end{barticle}
\endbibitem

\bibitem[\protect\citeauthoryear{Mao et~al.}{2021}]{maoconstructionvgn}
\begin{bchapter}
\bauthor{\bsnm{Mao}, \binits{S.}},
\bauthor{\bsnm{Tseng}, \binits{C.-H.}},
\bauthor{\bsnm{Shang}, \binits{J.}},
\bauthor{\bsnm{Wu}, \binits{Y.}},
\bauthor{\bsnm{Zeng}, \binits{X.-J.}}:
\bctitle{{Construction cost index prediction: A visibility graph network
  method}}.
In: \bbtitle{2021 International Joint Conference on Neural Networks (IJCNN)},
pp. \bfpage{1}--\blpage{6}
(\byear{2021}).
\doiurl{10.1109/ijcnn52387.2021.9534002}
\end{bchapter}
\endbibitem

\bibitem[\protect\citeauthoryear{Wu et~al.}{2026}]{metapathmirna}
\begin{barticle}
\bauthor{\bsnm{Wu}, \binits{M.-Y.}},
\bauthor{\bsnm{Hu}, \binits{P.-W.}},
\bauthor{\bsnm{You}, \binits{Z.-H.}},
\bauthor{\bsnm{Zhang}, \binits{J.}},
\bauthor{\bsnm{Hu}, \binits{L.}},
\bauthor{\bsnm{Luo}, \binits{X.}}:
\batitle{{Graph-based prediction of miRNA-drug associations with multisource
  information and metapath enhancement matrices}}.
\bjtitle{IEEE Journal of Biomedical and Health Informatics}
\bvolume{30}(\bissue{6}),
\bfpage{4513}--\blpage{4524}
(\byear{2026})
\doiurl{10.1109/jbhi.2025.3558303}
\end{barticle}
\endbibitem

\bibitem[\protect\citeauthoryear{Cheng et~al.}{2022}]{densitypeakspectral}
\begin{barticle}
\bauthor{\bsnm{Cheng}, \binits{D.}},
\bauthor{\bsnm{Huang}, \binits{J.}},
\bauthor{\bsnm{Zhang}, \binits{S.}},
\bauthor{\bsnm{Zhang}, \binits{X.}},
\bauthor{\bsnm{Luo}, \binits{X.}}:
\batitle{{A novel approximate spectral clustering algorithm with dense cores
  and density peaks}}.
\bjtitle{IEEE Transactions on Systems, Man, and Cybernetics: Systems}
\bvolume{52}(\bissue{4}),
\bfpage{2348}--\blpage{2360}
(\byear{2022})
\doiurl{10.1109/tsmc.2021.3049490}
\end{barticle}
\endbibitem

\bibitem[\protect\citeauthoryear{Li et~al.}{2026a}]{darkan}
\begin{barticle}
\bauthor{\bsnm{Li}, \binits{J.}},
\bauthor{\bsnm{Xu}, \binits{M.}},
\bauthor{\bsnm{Tu}, \binits{W.}},
\bauthor{\bsnm{Zeng}, \binits{Y.}},
\bauthor{\bsnm{Huang}, \binits{Z.}},
\bauthor{\bsnm{Valkama}, \binits{M.}},
\bauthor{\bsnm{Song}, \binits{C.}}:
\batitle{{DARKAN: daily activity recognition using optimized wavelet-based
  Kolmogorov-Arnold networks}}.
\bjtitle{IEEE Transactions on Artificial Intelligence}
\bvolume{7}(\bissue{5}),
\bfpage{2841}--\blpage{2857}
(\byear{2026})
\doiurl{10.1109/tai.2025.3627523}
\end{barticle}
\endbibitem

\bibitem[\protect\citeauthoryear{Li et~al.}{2026b}]{dwsen}
\begin{barticle}
\bauthor{\bsnm{Li}, \binits{J.}},
\bauthor{\bsnm{Chu}, \binits{S.}},
\bauthor{\bsnm{Huang}, \binits{Z.}},
\bauthor{\bsnm{Cao}, \binits{X.}},
\bauthor{\bsnm{Yao}, \binits{Z.}},
\bauthor{\bsnm{Yang}, \binits{F.}},
\bauthor{\bsnm{Song}, \binits{C.}}:
\batitle{{DWSen: dual-path wavelet-attention KAN for joint activity and indoor
  location sensing}}.
\bjtitle{IEEE Transactions on Mobile Computing}
\bvolume{25}(\bissue{8}),
\bfpage{11949}--\blpage{11964}
(\byear{2026})
\doiurl{10.1109/tmc.2026.3668636}
\end{barticle}
\endbibitem

\bibitem[\protect\citeauthoryear{Xu et~al.}{2023}]{hrstlr}
\begin{barticle}
\bauthor{\bsnm{Xu}, \binits{X.}},
\bauthor{\bsnm{Lin}, \binits{M.}},
\bauthor{\bsnm{Luo}, \binits{X.}},
\bauthor{\bsnm{Xu}, \binits{Z.}}:
\batitle{{HRST-LR: A Hessian regularization spatio-temporal low rank algorithm
  for traffic data imputation}}.
\bjtitle{IEEE Transactions on Intelligent Transportation Systems}
\bvolume{24}(\bissue{10}),
\bfpage{11001}--\blpage{11017}
(\byear{2023})
\end{barticle}
\endbibitem

\bibitem[\protect\citeauthoryear{Yuan et~al.}{2023}]{kalmanlatent}
\begin{barticle}
\bauthor{\bsnm{Yuan}, \binits{Y.}},
\bauthor{\bsnm{Luo}, \binits{X.}},
\bauthor{\bsnm{Shang}, \binits{M.}},
\bauthor{\bsnm{Wang}, \binits{Z.}}:
\batitle{{A Kalman-filter-incorporated latent factor analysis model for
  temporally dynamic sparse data}}.
\bjtitle{IEEE Transactions on Cybernetics}
\bvolume{53}(\bissue{9}),
\bfpage{5788}--\blpage{5801}
(\byear{2023})
\end{barticle}
\endbibitem

\bibitem[\protect\citeauthoryear{Yuan et~al.}{2022}]{multilayerlatent}
\begin{barticle}
\bauthor{\bsnm{Yuan}, \binits{Y.}},
\bauthor{\bsnm{He}, \binits{Q.}},
\bauthor{\bsnm{Luo}, \binits{X.}},
\bauthor{\bsnm{Shang}, \binits{M.}}:
\batitle{{A multilayered-and-randomized latent factor model for
  high-dimensional and sparse matrices}}.
\bjtitle{IEEE Transactions on Big Data}
\bvolume{8}(\bissue{3}),
\bfpage{784}--\blpage{794}
(\byear{2022})
\end{barticle}
\endbibitem

\bibitem[\protect\citeauthoryear{Wu et~al.}{2023}]{dsdnlfm}
\begin{barticle}
\bauthor{\bsnm{Wu}, \binits{D.}},
\bauthor{\bsnm{Zhang}, \binits{P.}},
\bauthor{\bsnm{He}, \binits{Y.}},
\bauthor{\bsnm{Luo}, \binits{X.}}:
\batitle{{A double-space and double-norm ensembled latent factor model for
  highly accurate web service QoS prediction}}.
\bjtitle{IEEE Transactions on Services Computing}
\bvolume{16}(\bissue{2}),
\bfpage{802}--\blpage{814}
(\byear{2023})
\end{barticle}
\endbibitem

\bibitem[\protect\citeauthoryear{Yuan et~al.}{2023}]{adaptivefactor}
\begin{barticle}
\bauthor{\bsnm{Yuan}, \binits{Y.}},
\bauthor{\bsnm{Wang}, \binits{R.}},
\bauthor{\bsnm{Yuan}, \binits{G.}},
\bauthor{\bsnm{Xin}, \binits{L.}}:
\batitle{{An adaptive divergence-based non-negative latent factor model}}.
\bjtitle{IEEE Transactions on Systems, Man, and Cybernetics: Systems}
\bvolume{53}(\bissue{10}),
\bfpage{6475}--\blpage{6487}
(\byear{2023})
\end{barticle}
\endbibitem

\bibitem[\protect\citeauthoryear{Lin et~al.}{2025}]{dimensionpreservedtraffic}
\begin{barticle}
\bauthor{\bsnm{Lin}, \binits{M.}},
\bauthor{\bsnm{Liu}, \binits{J.}},
\bauthor{\bsnm{Chen}, \binits{H.}},
\bauthor{\bsnm{Xu}, \binits{X.}},
\bauthor{\bsnm{Luo}, \binits{X.}},
\bauthor{\bsnm{Xu}, \binits{Z.}}:
\batitle{{A 3D convolution-incorporated dimension preserved decomposition model
  for traffic data prediction}}.
\bjtitle{IEEE Transactions on Intelligent Transportation Systems}
\bvolume{26}(\bissue{1}),
\bfpage{673}--\blpage{690}
(\byear{2025})
\doiurl{10.1109/tits.2024.3486963}
\end{barticle}
\endbibitem

\bibitem[\protect\citeauthoryear{Bi et~al.}{2025}]{dynamicgraphmixer}
\begin{barticle}
\bauthor{\bsnm{Bi}, \binits{F.}},
\bauthor{\bsnm{He}, \binits{T.}},
\bauthor{\bsnm{Ong}, \binits{Y.-S.}},
\bauthor{\bsnm{Luo}, \binits{X.}}:
\batitle{{Discovering spatiotemporal-individual coupled features from
  nonstandard tensors---A novel dynamic graph mixer approach}}.
\bjtitle{IEEE Transactions on Neural Networks and Learning Systems}
\bvolume{36}(\bissue{11}),
\bfpage{19834}--\blpage{19848}
(\byear{2025})
\doiurl{10.1109/tnnls.2025.3592692}
\end{barticle}
\endbibitem

\bibitem[\protect\citeauthoryear{Luo et~al.}{2026}]{spatiotemporalgnnlf}
\begin{barticle}
\bauthor{\bsnm{Luo}, \binits{X.}},
\bauthor{\bsnm{Bi}, \binits{F.}},
\bauthor{\bsnm{He}, \binits{T.}}:
\batitle{{Spatiotemporal graph neural network-incorporated latent factorization
  of tensors for dynamic QoS estimation}}.
\bjtitle{IEEE/CAA Journal of Automatica Sinica}
\bvolume{13}(\bissue{7}),
\bfpage{1642}--\blpage{1656}
(\byear{2026})
\doiurl{10.1109/jas.2025.125750}
\end{barticle}
\endbibitem

\bibitem[\protect\citeauthoryear{Wu et~al.}{2022}]{pidweightednetworks}
\begin{barticle}
\bauthor{\bsnm{Wu}, \binits{H.}},
\bauthor{\bsnm{Luo}, \binits{X.}},
\bauthor{\bsnm{Zhou}, \binits{M.}},
\bauthor{\bsnm{Rawa}, \binits{M.J.}},
\bauthor{\bsnm{Sedraoui}, \binits{K.}},
\bauthor{\bsnm{Albeshri}, \binits{A.}}:
\batitle{{A PID-incorporated latent factorization of tensors approach to
  dynamically weighted directed network analysis}}.
\bjtitle{IEEE/CAA Journal of Automatica Sinica}
\bvolume{9}(\bissue{3}),
\bfpage{533}--\blpage{546}
(\byear{2022})
\doiurl{10.1109/jas.2021.1004308}
\end{barticle}
\endbibitem

\bibitem[\protect\citeauthoryear{Wang et~al.}{2025}]{ttae}
\begin{bchapter}
\bauthor{\bsnm{Wang}, \binits{Q.}},
\bauthor{\bsnm{Zhang}, \binits{Z.}},
\bauthor{\bsnm{Feng}, \binits{W.}},
\bauthor{\bsnm{Tao}, \binits{Z.}},
\bauthor{\bsnm{Gao}, \binits{Q.}}:
\bctitle{{Contrastive multi-view subspace clustering via tensor transformers
  autoencoder}}.
In: \bbtitle{Proceedings of the AAAI Conference on Artificial Intelligence},
vol. \bseriesno{39},
pp. \bfpage{21207}--\blpage{21215}
(\byear{2025}).
\doiurl{10.1609/aaai.v39i20.35419}
\end{bchapter}
\endbibitem

\bibitem[\protect\citeauthoryear{Li et~al.}{2024}]{saliencyatt}
\begin{barticle}
\bauthor{\bsnm{Li}, \binits{J.}},
\bauthor{\bsnm{Tan}, \binits{F.}},
\bauthor{\bsnm{He}, \binits{C.}},
\bauthor{\bsnm{Wang}, \binits{Z.}},
\bauthor{\bsnm{Song}, \binits{H.}},
\bauthor{\bsnm{Hu}, \binits{P.}},
\bauthor{\bsnm{Luo}, \binits{X.}}:
\batitle{{Saliency-aware dual embedded attention network for multivariate
  time-series forecasting in information technology operations}}.
\bjtitle{IEEE Transactions on Industrial Informatics}
\bvolume{20}(\bissue{3}),
\bfpage{4206}--\blpage{4217}
(\byear{2024})
\end{barticle}
\endbibitem

\bibitem[\protect\citeauthoryear{Xu et~al.}{2025}]{attentionneuralfactor}
\begin{barticle}
\bauthor{\bsnm{Xu}, \binits{X.}},
\bauthor{\bsnm{Lin}, \binits{M.}},
\bauthor{\bsnm{Xu}, \binits{Z.}},
\bauthor{\bsnm{Luo}, \binits{X.}}:
\batitle{{Attention-mechanism-based neural latent-factorization-of-tensors
  model}}.
\bjtitle{ACM Transactions on Knowledge Discovery from Data}
\bvolume{19}(\bissue{4}),
\bfpage{1}--\blpage{27}
(\byear{2025})
\doiurl{10.1145/3719295}
\end{barticle}
\endbibitem

\bibitem[\protect\citeauthoryear{Hou et~al.}{2026}]{selfattendingtucker}
\begin{barticle}
\bauthor{\bsnm{Hou}, \binits{Y.}},
\bauthor{\bsnm{Tang}, \binits{P.}},
\bauthor{\bsnm{Luo}, \binits{X.}}:
\batitle{{Multi-aspect self-attending neural Tucker factorization for
  spatiotemporal representation learning}}.
\bjtitle{IEEE/CAA Journal of Automatica Sinica}
\bvolume{13}(\bissue{4}),
\bfpage{986}--\blpage{988}
(\byear{2026})
\doiurl{10.1109/jas.2025.125723}
\end{barticle}
\endbibitem

\bibitem[\protect\citeauthoryear{Mao and Zeng}{2023}]{visibilityattention}
\begin{bchapter}
\bauthor{\bsnm{Mao}, \binits{S.}},
\bauthor{\bsnm{Zeng}, \binits{X.-J.}}:
\bctitle{{Learning visibility attention graph representation for time series
  forecasting}}.
In: \bbtitle{Proceedings of the 32nd ACM International Conference on
  Information and Knowledge Management (CIKM)},
pp. \bfpage{4180}--\blpage{4184}.
\bpublisher{ACM}, \blocation{???}
(\byear{2023}).
\doiurl{10.1145/3583780.3615289}
\end{bchapter}
\endbibitem

\bibitem[\protect\citeauthoryear{Tang and Luo}{2025}]{neuraltucker}
\begin{barticle}
\bauthor{\bsnm{Tang}, \binits{P.}},
\bauthor{\bsnm{Luo}, \binits{X.}}:
\batitle{{Neural Tucker factorization}}.
\bjtitle{IEEE/CAA Journal of Automatica Sinica}
\bvolume{12}(\bissue{2}),
\bfpage{475}--\blpage{477}
(\byear{2025})
\doiurl{10.1109/jas.2024.124977}
\end{barticle}
\endbibitem

\bibitem[\protect\citeauthoryear{Tang et~al.}{2025}]{autoneuraltucker}
\begin{barticle}
\bauthor{\bsnm{Tang}, \binits{P.}},
\bauthor{\bsnm{Luo}, \binits{X.}},
\bauthor{\bsnm{Woodcock}, \binits{J.}}:
\batitle{{Auto-encoding neural Tucker factorization}}.
\bjtitle{IEEE Transactions on Knowledge and Data Engineering}
\bvolume{37}(\bissue{10}),
\bfpage{5795}--\blpage{5807}
(\byear{2025})
\doiurl{10.1109/tkde.2025.3590198}
\end{barticle}
\endbibitem

\bibitem[\protect\citeauthoryear{Liao et~al.}{2025}]{tensorcausalconv}
\begin{barticle}
\bauthor{\bsnm{Liao}, \binits{X.}},
\bauthor{\bsnm{Wu}, \binits{H.}},
\bauthor{\bsnm{Luo}, \binits{X.}}:
\batitle{{A novel tensor causal convolution network model for highly-accurate
  representation to spatio-temporal data}}.
\bjtitle{IEEE Transactions on Automation Science and Engineering}
\bvolume{22},
\bfpage{19525}--\blpage{19537}
(\byear{2025})
\doiurl{10.1109/tase.2025.3595545}
\end{barticle}
\endbibitem

\bibitem[\protect\citeauthoryear{He and Luo}{2026}]{tensororthcompression}
\begin{barticle}
\bauthor{\bsnm{He}, \binits{Y.}},
\bauthor{\bsnm{Luo}, \binits{X.}}:
\batitle{{Tensor low-rank orthogonal compression for convolutional neural
  networks}}.
\bjtitle{IEEE/CAA Journal of Automatica Sinica}
\bvolume{13}(\bissue{1}),
\bfpage{227}--\blpage{229}
(\byear{2026})
\doiurl{10.1109/jas.2025.125213}
\end{barticle}
\endbibitem

\bibitem[\protect\citeauthoryear{Chen et~al.}{2025}]{neighborhoodresonance}
\begin{barticle}
\bauthor{\bsnm{Chen}, \binits{J.}},
\bauthor{\bsnm{Yuan}, \binits{Y.}},
\bauthor{\bsnm{Luo}, \binits{X.}},
\bauthor{\bsnm{Gao}, \binits{X.}}:
\batitle{{An adaptive neighborhood-resonated graph convolution network for
  undirected weighted graph representation}}.
\bjtitle{IEEE Transactions on Neural Networks and Learning Systems}
\bvolume{36}(\bissue{11}),
\bfpage{19939}--\blpage{19950}
(\byear{2025})
\doiurl{10.1109/tnnls.2025.3589224}
\end{barticle}
\endbibitem

\bibitem[\protect\citeauthoryear{Yuan et~al.}{2025}]{nodecollaborationgcn}
\begin{barticle}
\bauthor{\bsnm{Yuan}, \binits{Y.}},
\bauthor{\bsnm{Wang}, \binits{Y.}},
\bauthor{\bsnm{Luo}, \binits{X.}}:
\batitle{{A node-collaboration-informed graph convolutional network for highly
  accurate representation to undirected weighted graph}}.
\bjtitle{IEEE Transactions on Neural Networks and Learning Systems}
\bvolume{36}(\bissue{6}),
\bfpage{11507}--\blpage{11519}
(\byear{2025})
\doiurl{10.1109/tnnls.2024.3514652}
\end{barticle}
\endbibitem

\bibitem[\protect\citeauthoryear{He et~al.}{2026}]{modulargcn}
\begin{barticle}
\bauthor{\bsnm{He}, \binits{T.}},
\bauthor{\bsnm{Duan}, \binits{Z.}},
\bauthor{\bsnm{Luo}, \binits{X.}}:
\batitle{{Modularized graph convolutional network}}.
\bjtitle{IEEE/CAA Journal of Automatica Sinica}
\bvolume{13}(\bissue{3}),
\bfpage{737}--\blpage{739}
(\byear{2026})
\doiurl{10.1109/jas.2025.125336}
\end{barticle}
\endbibitem

\bibitem[\protect\citeauthoryear{Bi et~al.}{2025}]{graphlinearpooling}
\begin{barticle}
\bauthor{\bsnm{Bi}, \binits{F.}},
\bauthor{\bsnm{He}, \binits{T.}},
\bauthor{\bsnm{Ong}, \binits{Y.-S.}},
\bauthor{\bsnm{Luo}, \binits{X.}}:
\batitle{{Graph linear convolution pooling for learning in incomplete
  high-dimensional data}}.
\bjtitle{IEEE Transactions on Knowledge and Data Engineering}
\bvolume{37}(\bissue{4}),
\bfpage{1838}--\blpage{1852}
(\byear{2025})
\doiurl{10.1109/tkde.2024.3524627}
\end{barticle}
\endbibitem

\bibitem[\protect\citeauthoryear{Kipf and Welling}{2017}]{gcn}
\begin{bchapter}
\bauthor{\bsnm{Kipf}, \binits{T.N.}},
\bauthor{\bsnm{Welling}, \binits{M.}}:
\bctitle{{Semi-supervised classification with graph convolutional networks}}.
In: \bbtitle{International Conference on Learning Representations (ICLR)}
(\byear{2017}).
\burl{https://arxiv.org/abs/1609.02907}
\end{bchapter}
\endbibitem

\bibitem[\protect\citeauthoryear{Luo et~al.}{2023}]{vgae}
\begin{barticle}
\bauthor{\bsnm{Luo}, \binits{X.}},
\bauthor{\bsnm{Wang}, \binits{L.}},
\bauthor{\bsnm{Hu}, \binits{P.}},
\bauthor{\bsnm{Hu}, \binits{L.}}:
\batitle{{Predicting protein-protein interactions using sequence and network
  information via variational graph autoencoder}}.
\bjtitle{IEEE/ACM Transactions on Computational Biology and Bioinformatics}
\bvolume{20}(\bissue{5}),
\bfpage{3182}--\blpage{3194}
(\byear{2023})
\end{barticle}
\endbibitem

\bibitem[\protect\citeauthoryear{Wu et~al.}{2022}]{l1l2lfm}
\begin{barticle}
\bauthor{\bsnm{Wu}, \binits{D.}},
\bauthor{\bsnm{Shang}, \binits{M.}},
\bauthor{\bsnm{Luo}, \binits{X.}},
\bauthor{\bsnm{Wang}, \binits{Z.}}:
\batitle{{An L1-and-L2-norm-oriented latent factor model for recommender
  systems}}.
\bjtitle{IEEE Transactions on Neural Networks and Learning Systems}
\bvolume{33}(\bissue{10}),
\bfpage{5775}--\blpage{5788}
(\byear{2022})
\end{barticle}
\endbibitem

\bibitem[\protect\citeauthoryear{Qin and Luo}{2024}]{asyncfuzzysgd}
\begin{barticle}
\bauthor{\bsnm{Qin}, \binits{W.}},
\bauthor{\bsnm{Luo}, \binits{X.}}:
\batitle{{Asynchronous parallel fuzzy stochastic gradient descent for
  high-dimensional incomplete data representation}}.
\bjtitle{IEEE Transactions on Fuzzy Systems}
\bvolume{32}(\bissue{2}),
\bfpage{445}--\blpage{459}
(\byear{2024})
\end{barticle}
\endbibitem

\bibitem[\protect\citeauthoryear{Luo et~al.}{2023}]{networkrepr}
\begin{barticle}
\bauthor{\bsnm{Luo}, \binits{X.}},
\bauthor{\bsnm{Zhou}, \binits{Y.}},
\bauthor{\bsnm{Liu}, \binits{Z.}},
\bauthor{\bsnm{Zhou}, \binits{M.}}:
\batitle{{Fast and accurate non-negative latent factor analysis of
  high-dimensional and sparse matrices in recommender systems}}.
\bjtitle{IEEE Transactions on Knowledge and Data Engineering}
\bvolume{35}(\bissue{4}),
\bfpage{3897}--\blpage{3911}
(\byear{2023})
\end{barticle}
\endbibitem

\bibitem[\protect\citeauthoryear{Li et~al.}{2023}]{dynamicnetwork}
\begin{barticle}
\bauthor{\bsnm{Li}, \binits{W.}},
\bauthor{\bsnm{Luo}, \binits{X.}},
\bauthor{\bsnm{Yuan}, \binits{H.}},
\bauthor{\bsnm{Zhou}, \binits{M.}}:
\batitle{{A momentum-accelerated Hessian-vector-based latent factor analysis
  model}}.
\bjtitle{IEEE Transactions on Services Computing}
\bvolume{16}(\bissue{2}),
\bfpage{830}--\blpage{844}
(\byear{2023})
\end{barticle}
\endbibitem

\bibitem[\protect\citeauthoryear{Luo et~al.}{2026}]{radarattn}
\begin{barticle}
\bauthor{\bsnm{Luo}, \binits{F.}},
\bauthor{\bsnm{Li}, \binits{A.}},
\bauthor{\bsnm{Jiang}, \binits{B.}},
\bauthor{\bsnm{Ma}, \binits{J.}},
\bauthor{\bsnm{Wu}, \binits{K.}},
\bauthor{\bsnm{Wang}, \binits{L.}},
\bauthor{\bsnm{Huang}, \binits{Z.}}:
\batitle{{RadarAttn: efficient radar-based human activity recognition by
  integrating visual attention and self-attention}}.
\bjtitle{IEEE Transactions on Networking}
\bvolume{34},
\bfpage{1582}--\blpage{1595}
(\byear{2026})
\doiurl{10.1109/ton.2025.3627399}
\end{barticle}
\endbibitem

\bibitem[\protect\citeauthoryear{Tseng et~al.}{2022}]{upanets}
\begin{barticle}
\bauthor{\bsnm{Tseng}, \binits{C.-H.}},
\bauthor{\bsnm{Lee}, \binits{S.-J.}},
\bauthor{\bsnm{Feng}, \binits{J.}},
\bauthor{\bsnm{Mao}, \binits{S.}},
\bauthor{\bsnm{Wu}, \binits{Y.-P.}},
\bauthor{\bsnm{Shang}, \binits{J.-Y.}},
\bauthor{\bsnm{Zeng}, \binits{X.-J.}}:
\batitle{{UPANets: learning from the universal pixel attention neworks}}.
\bjtitle{Entropy}
\bvolume{24}(\bissue{9}),
\bfpage{1243}
(\byear{2022})
\doiurl{10.3390/e24091243}
\end{barticle}
\endbibitem

\bibitem[\protect\citeauthoryear{Qi et~al.}{2026}]{scrsnet}
\begin{barticle}
\bauthor{\bsnm{Qi}, \binits{L.}},
\bauthor{\bsnm{Cheng}, \binits{J.-a.}},
\bauthor{\bsnm{Dong}, \binits{Y.}},
\bauthor{\bsnm{Wu}, \binits{C.}},
\bauthor{\bsnm{Huang}, \binits{Z.}},
\bauthor{\bsnm{Gao}, \binits{M.}}:
\batitle{{SCRSNet: an efficient crowd counting via lightweight spatial-channel
  reconstructive and scale-aware network}}.
\bjtitle{Expert Systems}
\bvolume{43}(\bissue{10}),
\bfpage{70409}
(\byear{2026})
\doiurl{10.1111/exsy.70409}
\end{barticle}
\endbibitem

\bibitem[\protect\citeauthoryear{Lin et~al.}{2025}]{neurallatentfactors}
\begin{barticle}
\bauthor{\bsnm{Lin}, \binits{M.}},
\bauthor{\bsnm{Lin}, \binits{X.}},
\bauthor{\bsnm{Xu}, \binits{X.}},
\bauthor{\bsnm{Xu}, \binits{Z.}},
\bauthor{\bsnm{Luo}, \binits{X.}}:
\batitle{{Neural networks-incorporated latent factor analysis for
  high-dimensional and incomplete data}}.
\bjtitle{IEEE Transactions on Systems, Man, and Cybernetics: Systems}
\bvolume{55}(\bissue{10}),
\bfpage{7302}--\blpage{7314}
(\byear{2025})
\doiurl{10.1109/tsmc.2025.3583919}
\end{barticle}
\endbibitem

\bibitem[\protect\citeauthoryear{Bi et~al.}{2024}]{nonnegativeautoencoder}
\begin{barticle}
\bauthor{\bsnm{Bi}, \binits{F.}},
\bauthor{\bsnm{He}, \binits{T.}},
\bauthor{\bsnm{Luo}, \binits{X.}}:
\batitle{{A fast nonnegative autoencoder-based approach to latent feature
  analysis on high-dimensional and incomplete data}}.
\bjtitle{IEEE Transactions on Services Computing}
\bvolume{17}(\bissue{3}),
\bfpage{733}--\blpage{746}
(\byear{2024})
\doiurl{10.1109/tsc.2023.3319713}
\end{barticle}
\endbibitem

\bibitem[\protect\citeauthoryear{Yang
  et~al.}{2025}]{bayesianattributedclustering}
\begin{barticle}
\bauthor{\bsnm{Yang}, \binits{Y.}},
\bauthor{\bsnm{Hu}, \binits{L.}},
\bauthor{\bsnm{Li}, \binits{G.}},
\bauthor{\bsnm{Li}, \binits{D.}},
\bauthor{\bsnm{Hu}, \binits{P.}},
\bauthor{\bsnm{Luo}, \binits{X.}}:
\batitle{{Link-based attributed graph clustering via approximate generative
  Bayesian learning}}.
\bjtitle{IEEE Transactions on Systems, Man, and Cybernetics: Systems}
\bvolume{55}(\bissue{8}),
\bfpage{5730}--\blpage{5743}
(\byear{2025})
\doiurl{10.1109/tsmc.2025.3572738}
\end{barticle}
\endbibitem

\bibitem[\protect\citeauthoryear{Hu
  et~al.}{2022}]{inductiveattributedclustering}
\begin{barticle}
\bauthor{\bsnm{Hu}, \binits{L.}},
\bauthor{\bsnm{Yang}, \binits{S.}},
\bauthor{\bsnm{Luo}, \binits{X.}},
\bauthor{\bsnm{Zhou}, \binits{M.}}:
\batitle{{An algorithm of inductively identifying clusters from attributed
  graphs}}.
\bjtitle{IEEE Transactions on Big Data}
\bvolume{8}(\bissue{2}),
\bfpage{523}--\blpage{534}
(\byear{2022})
\doiurl{10.1109/tbdata.2020.2964544}
\end{barticle}
\endbibitem

\bibitem[\protect\citeauthoryear{Hu et~al.}{2021}]{overlappingppi}
\begin{barticle}
\bauthor{\bsnm{Hu}, \binits{L.}},
\bauthor{\bsnm{Zhang}, \binits{J.}},
\bauthor{\bsnm{Pan}, \binits{X.}},
\bauthor{\bsnm{Luo}, \binits{X.}},
\bauthor{\bsnm{Yuan}, \binits{H.}}:
\batitle{{An effective link-based clustering algorithm for detecting
  overlapping protein complexes in protein-protein interaction networks}}.
\bjtitle{IEEE Transactions on Network Science and Engineering}
\bvolume{8}(\bissue{4}),
\bfpage{3275}--\blpage{3289}
(\byear{2021})
\doiurl{10.1109/tnse.2021.3109880}
\end{barticle}
\endbibitem

\bibitem[\protect\citeauthoryear{Wu et~al.}{2022}]{posteriorneighborhoodlf}
\begin{barticle}
\bauthor{\bsnm{Wu}, \binits{D.}},
\bauthor{\bsnm{He}, \binits{Q.}},
\bauthor{\bsnm{Luo}, \binits{X.}},
\bauthor{\bsnm{Shang}, \binits{M.}},
\bauthor{\bsnm{He}, \binits{Y.}},
\bauthor{\bsnm{Wang}, \binits{G.}}:
\batitle{{A posterior-neighborhood-regularized latent factor model for highly
  accurate web service QoS prediction}}.
\bjtitle{IEEE Transactions on Services Computing}
\bvolume{15}(\bissue{2}),
\bfpage{793}--\blpage{805}
(\byear{2022})
\doiurl{10.1109/tsc.2019.2961895}
\end{barticle}
\endbibitem

\bibitem[\protect\citeauthoryear{Zhao et~al.}{2025}]{ammgc}
\begin{bchapter}
\bauthor{\bsnm{Zhao}, \binits{B.}},
\bauthor{\bsnm{Wang}, \binits{Q.}},
\bauthor{\bsnm{Ding}, \binits{Z.}},
\bauthor{\bsnm{Gao}, \binits{Q.}}:
\bctitle{{Attribute-missing multi-view graph clustering}}.
In: \bbtitle{Proceedings of the IEEE/CVF Conference on Computer Vision and
  Pattern Recognition (CVPR)},
pp. \bfpage{25832}--\blpage{25841}
(\byear{2025})
\end{bchapter}
\endbibitem

\bibitem[\protect\citeauthoryear{Wang et~al.}{2022}]{multiconstraint}
\begin{barticle}
\bauthor{\bsnm{Wang}, \binits{Q.}},
\bauthor{\bsnm{Liu}, \binits{X.}},
\bauthor{\bsnm{Shang}, \binits{T.}},
\bauthor{\bsnm{Liu}, \binits{Z.}},
\bauthor{\bsnm{Yang}, \binits{H.}},
\bauthor{\bsnm{Luo}, \binits{X.}}:
\batitle{{Multi-constrained embedding for accurate community detection on
  undirected networks}}.
\bjtitle{IEEE Transactions on Network Science and Engineering}
\bvolume{9}(\bissue{5}),
\bfpage{3675}--\blpage{3690}
(\byear{2022})
\end{barticle}
\endbibitem

\bibitem[\protect\citeauthoryear{Zhou et~al.}{2023}]{cryptembedding}
\begin{barticle}
\bauthor{\bsnm{Zhou}, \binits{Y.}},
\bauthor{\bsnm{Luo}, \binits{X.}},
\bauthor{\bsnm{Zhou}, \binits{M.}}:
\batitle{{Cryptocurrency transaction network embedding from static and dynamic
  perspectives: An overview}}.
\bjtitle{IEEE/CAA Journal of Automatica Sinica}
\bvolume{10}(\bissue{5}),
\bfpage{1105}--\blpage{1121}
(\byear{2023})
\end{barticle}
\endbibitem

\bibitem[\protect\citeauthoryear{Wu
  et~al.}{2024}]{finegrainedtensorregularization}
\begin{barticle}
\bauthor{\bsnm{Wu}, \binits{H.}},
\bauthor{\bsnm{Qiao}, \binits{Y.}},
\bauthor{\bsnm{Luo}, \binits{X.}}:
\batitle{{A fine-grained regularization scheme for non-negative latent
  factorization of high-dimensional and incomplete tensors}}.
\bjtitle{IEEE Transactions on Services Computing}
\bvolume{17}(\bissue{6}),
\bfpage{3006}--\blpage{3021}
(\byear{2024})
\doiurl{10.1109/tsc.2024.3486171}
\end{barticle}
\endbibitem

\bibitem[\protect\citeauthoryear{Wu et~al.}{2022}]{diversifiedtensorreg}
\begin{barticle}
\bauthor{\bsnm{Wu}, \binits{H.}},
\bauthor{\bsnm{Luo}, \binits{X.}},
\bauthor{\bsnm{Zhou}, \binits{M.}}:
\batitle{{Advancing non-negative latent factorization of tensors with
  diversified regularization schemes}}.
\bjtitle{IEEE Transactions on Services Computing}
\bvolume{15}(\bissue{3}),
\bfpage{1334}--\blpage{1344}
(\byear{2022})
\doiurl{10.1109/tsc.2020.2988760}
\end{barticle}
\endbibitem

\bibitem[\protect\citeauthoryear{Yuan
  et~al.}{2024}]{adaptiveindustrialdivergence}
\begin{barticle}
\bauthor{\bsnm{Yuan}, \binits{Y.}},
\bauthor{\bsnm{Luo}, \binits{X.}},
\bauthor{\bsnm{Zhou}, \binits{M.}}:
\batitle{{Adaptive divergence-based non-negative latent factor analysis of
  high-dimensional and incomplete matrices from industrial applications}}.
\bjtitle{IEEE Transactions on Emerging Topics in Computational Intelligence}
\bvolume{8}(\bissue{2}),
\bfpage{1209}--\blpage{1222}
(\byear{2024})
\doiurl{10.1109/tetci.2023.3332550}
\end{barticle}
\endbibitem

\bibitem[\protect\citeauthoryear{Zhong et~al.}{2024}]{adaptiveadmmlf}
\begin{barticle}
\bauthor{\bsnm{Zhong}, \binits{Y.}},
\bauthor{\bsnm{Liu}, \binits{K.}},
\bauthor{\bsnm{Gao}, \binits{S.}},
\bauthor{\bsnm{Luo}, \binits{X.}}:
\batitle{{Alternating-direction-method of multipliers-based adaptive
  nonnegative latent factor analysis}}.
\bjtitle{IEEE Transactions on Emerging Topics in Computational Intelligence}
\bvolume{8}(\bissue{5}),
\bfpage{3544}--\blpage{3558}
(\byear{2024})
\doiurl{10.1109/tetci.2024.3420735}
\end{barticle}
\endbibitem

\bibitem[\protect\citeauthoryear{Lin et~al.}{2025}]{momentumbiasedlf}
\begin{barticle}
\bauthor{\bsnm{Lin}, \binits{M.}},
\bauthor{\bsnm{Yang}, \binits{H.}},
\bauthor{\bsnm{Xu}, \binits{X.}},
\bauthor{\bsnm{Lin}, \binits{L.}},
\bauthor{\bsnm{Xu}, \binits{Z.}},
\bauthor{\bsnm{Luo}, \binits{X.}}:
\batitle{{Momentum-accelerated and biased unconstrained non-negative latent
  factor model for handling high-dimensional and incomplete data}}.
\bjtitle{ACM Transactions on Knowledge Discovery from Data}
\bvolume{19}(\bissue{3}),
\bfpage{72}
(\byear{2025})
\doiurl{10.1145/3717069}
\end{barticle}
\endbibitem

\bibitem[\protect\citeauthoryear{Chen et~al.}{2024}]{nesterovtensorlf}
\begin{barticle}
\bauthor{\bsnm{Chen}, \binits{M.}},
\bauthor{\bsnm{Wang}, \binits{R.}},
\bauthor{\bsnm{Qiao}, \binits{Y.}},
\bauthor{\bsnm{Luo}, \binits{X.}}:
\batitle{{A generalized nesterov's accelerated gradient-incorporated
  non-negative latent-factorization-of-tensors model for efficient
  representation to dynamic QoS data}}.
\bjtitle{IEEE Transactions on Emerging Topics in Computational Intelligence}
\bvolume{8}(\bissue{3}),
\bfpage{2386}--\blpage{2400}
(\byear{2024})
\doiurl{10.1109/tetci.2024.3360338}
\end{barticle}
\endbibitem

\bibitem[\protect\citeauthoryear{Luo et~al.}{2020}]{temporalbiasedqos}
\begin{barticle}
\bauthor{\bsnm{Luo}, \binits{X.}},
\bauthor{\bsnm{Wu}, \binits{H.}},
\bauthor{\bsnm{Yuan}, \binits{H.}},
\bauthor{\bsnm{Zhou}, \binits{M.}}:
\batitle{{Temporal pattern-aware QoS prediction via biased non-negative latent
  factorization of tensors}}.
\bjtitle{IEEE Transactions on Cybernetics}
\bvolume{50}(\bissue{5}),
\bfpage{1798}--\blpage{1809}
(\byear{2020})
\doiurl{10.1109/tcyb.2019.2903736}
\end{barticle}
\endbibitem

\bibitem[\protect\citeauthoryear{Maynard et~al.}{2021}]{dlpfc}
\begin{barticle}
\bauthor{\bsnm{Maynard}, \binits{K.R.}},
\bauthor{\bsnm{Collado-Torres}, \binits{L.}},
\bauthor{\bsnm{Weber}, \binits{L.M.}},
\bauthor{\bsnm{Uytingco}, \binits{C.}},
\bauthor{\bsnm{Barry}, \binits{B.K.}},
\bauthor{\bsnm{Williams}, \binits{S.R.}},
\bauthor{\bsnm{Catallini}, \binits{J.L.}},
\bauthor{\bsnm{Tran}, \binits{M.N.}},
\bauthor{\bsnm{Besich}, \binits{Z.}},
\bauthor{\bsnm{Tippani}, \binits{M.}},
\bauthor{\bsnm{Chew}, \binits{J.}},
\bauthor{\bsnm{Yin}, \binits{Y.}},
\bauthor{\bsnm{Kleinman}, \binits{J.E.}},
\bauthor{\bsnm{Hyde}, \binits{T.M.}},
\bauthor{\bsnm{Rao}, \binits{N.}},
\bauthor{\bsnm{Hicks}, \binits{S.C.}},
\bauthor{\bsnm{Martinowich}, \binits{K.}},
\bauthor{\bsnm{Jaffe}, \binits{A.E.}}:
\batitle{{Transcriptome-scale spatial gene expression in the human dorsolateral
  prefrontal cortex}}.
\bjtitle{Nature Neuroscience}
\bvolume{24}(\bissue{3}),
\bfpage{425}--\blpage{436}
(\byear{2021})
\doiurl{10.1038/s41593-020-00787-0}
\end{barticle}
\endbibitem

\bibitem[\protect\citeauthoryear{{10x Genomics}}{2020}]{hbc}
\begin{botherref}
\oauthor{\bsnm{{10x Genomics}}}:
{Human breast cancer (Block A Section 1)}.
Visium Spatial Gene Expression dataset.
Accessed: Sep. 21, 2026.
(2020).
\url{https://www.10xgenomics.com/datasets/human-breast-cancer-block-a-section-1-1-standard-1-1-0}
\end{botherref}
\endbibitem

\bibitem[\protect\citeauthoryear{Wolf et~al.}{2018}]{scanpy}
\begin{barticle}
\bauthor{\bsnm{Wolf}, \binits{F.A.}},
\bauthor{\bsnm{Angerer}, \binits{P.}},
\bauthor{\bsnm{Theis}, \binits{F.J.}}:
\batitle{{SCANPY: Large-scale single-cell gene expression data analysis}}.
\bjtitle{Genome Biology}
\bvolume{19}(\bissue{1}),
\bfpage{15}
(\byear{2018})
\end{barticle}
\endbibitem

\bibitem[\protect\citeauthoryear{Wu et~al.}{2022}]{latentstreamselection}
\begin{barticle}
\bauthor{\bsnm{Wu}, \binits{D.}},
\bauthor{\bsnm{He}, \binits{Y.}},
\bauthor{\bsnm{Luo}, \binits{X.}},
\bauthor{\bsnm{Zhou}, \binits{M.}}:
\batitle{{A latent factor analysis-based approach to online sparse streaming
  feature selection}}.
\bjtitle{IEEE Transactions on Systems, Man, and Cybernetics: Systems}
\bvolume{52}(\bissue{11}),
\bfpage{6744}--\blpage{6758}
(\byear{2022})
\doiurl{10.1109/tsmc.2021.3096065}
\end{barticle}
\endbibitem

\bibitem[\protect\citeauthoryear{Xu et~al.}{2025a}]{threewaystreamselection}
\begin{barticle}
\bauthor{\bsnm{Xu}, \binits{R.}},
\bauthor{\bsnm{Wu}, \binits{D.}},
\bauthor{\bsnm{Wang}, \binits{R.}},
\bauthor{\bsnm{Luo}, \binits{X.}}:
\batitle{{A highly-accurate three-way decision-incorporated online sparse
  streaming features selection model}}.
\bjtitle{IEEE Transactions on Systems, Man, and Cybernetics: Systems}
\bvolume{55}(\bissue{6}),
\bfpage{4258}--\blpage{4272}
(\byear{2025})
\doiurl{10.1109/tsmc.2025.3548648}
\end{barticle}
\endbibitem

\bibitem[\protect\citeauthoryear{Xu et~al.}{2025b}]{fuzzystreamselection}
\begin{barticle}
\bauthor{\bsnm{Xu}, \binits{R.}},
\bauthor{\bsnm{Wu}, \binits{D.}},
\bauthor{\bsnm{Luo}, \binits{X.}}:
\batitle{{Recursion-and-fuzziness reinforced online sparse streaming feature
  selection}}.
\bjtitle{IEEE Transactions on Fuzzy Systems}
\bvolume{33}(\bissue{8}),
\bfpage{2574}--\blpage{2586}
(\byear{2025})
\doiurl{10.1109/tfuzz.2025.3569272}
\end{barticle}
\endbibitem

\bibitem[\protect\citeauthoryear{Song et~al.}{2022}]{fuzzyincomplete}
\begin{barticle}
\bauthor{\bsnm{Song}, \binits{Y.}},
\bauthor{\bsnm{Li}, \binits{M.}},
\bauthor{\bsnm{Zhu}, \binits{Z.}},
\bauthor{\bsnm{Yang}, \binits{G.}},
\bauthor{\bsnm{Luo}, \binits{X.}}:
\batitle{{Non-negative latent factor analysis-incorporated and feature-weighted
  fuzzy double c-means clustering for incomplete data}}.
\bjtitle{IEEE Transactions on Fuzzy Systems}
\bvolume{30}(\bissue{10}),
\bfpage{4165}--\blpage{4176}
(\byear{2022})
\end{barticle}
\endbibitem

\bibitem[\protect\citeauthoryear{Liu et~al.}{2022}]{communitydetect}
\begin{barticle}
\bauthor{\bsnm{Liu}, \binits{Z.}},
\bauthor{\bsnm{Yuan}, \binits{G.}},
\bauthor{\bsnm{Luo}, \binits{X.}}:
\batitle{{Symmetry and nonnegativity-constrained matrix factorization for
  community detection}}.
\bjtitle{IEEE/CAA Journal of Automatica Sinica}
\bvolume{9}(\bissue{9}),
\bfpage{1691}--\blpage{1693}
(\byear{2022})
\doiurl{10.1109/JAS.2022.105794}
\end{barticle}
\endbibitem

\bibitem[\protect\citeauthoryear{Hu et~al.}{2022}]{networkcluster}
\begin{barticle}
\bauthor{\bsnm{Hu}, \binits{L.}},
\bauthor{\bsnm{Pan}, \binits{X.}},
\bauthor{\bsnm{Tang}, \binits{Z.}},
\bauthor{\bsnm{Luo}, \binits{X.}}:
\batitle{{A fast fuzzy clustering algorithm for complex networks via a
  generalized momentum method}}.
\bjtitle{IEEE Transactions on Fuzzy Systems}
\bvolume{30}(\bissue{9}),
\bfpage{3473}--\blpage{3485}
(\byear{2022})
\end{barticle}
\endbibitem

\bibitem[\protect\citeauthoryear{Luo et~al.}{2022}]{networkembed}
\begin{barticle}
\bauthor{\bsnm{Luo}, \binits{X.}},
\bauthor{\bsnm{Zhou}, \binits{Y.}},
\bauthor{\bsnm{Liu}, \binits{Z.}},
\bauthor{\bsnm{Hu}, \binits{L.}},
\bauthor{\bsnm{Zhou}, \binits{M.}}:
\batitle{{Generalized Nesterov's acceleration-incorporated, non-negative and
  adaptive latent factor analysis}}.
\bjtitle{IEEE Transactions on Services Computing}
\bvolume{15}(\bissue{5}),
\bfpage{2809}--\blpage{2823}
(\byear{2022})
\end{barticle}
\endbibitem

\bibitem[\protect\citeauthoryear{Xu et~al.}{2024}]{sedr}
\begin{barticle}
\bauthor{\bsnm{Xu}, \binits{H.}},
\bauthor{\bsnm{Fu}, \binits{H.}},
\bauthor{\bsnm{Long}, \binits{Y.}},
\bauthor{\bsnm{Ang}, \binits{K.S.}},
\bauthor{\bsnm{Sethi}, \binits{R.}},
\bauthor{\bsnm{Chong}, \binits{K.}},
\bauthor{\bsnm{Li}, \binits{M.}},
\bauthor{\bsnm{Uddamvathanak}, \binits{R.}},
\bauthor{\bsnm{Lee}, \binits{H.K.}},
\bauthor{\bsnm{Ling}, \binits{J.}},
\bauthor{\bsnm{Chen}, \binits{A.}},
\bauthor{\bsnm{Shao}, \binits{L.}},
\bauthor{\bsnm{Liu}, \binits{L.}},
\bauthor{\bsnm{Chen}, \binits{J.}}:
\batitle{{Unsupervised spatially embedded deep representation of spatial
  transcriptomics}}.
\bjtitle{Genome Medicine}
\bvolume{16}(\bissue{1}),
\bfpage{12}
(\byear{2024})
\end{barticle}
\endbibitem

\bibitem[\protect\citeauthoryear{Hubert and Arabie}{1985}]{ari}
\begin{barticle}
\bauthor{\bsnm{Hubert}, \binits{L.}},
\bauthor{\bsnm{Arabie}, \binits{P.}}:
\batitle{{Comparing partitions}}.
\bjtitle{Journal of Classification}
\bvolume{2}(\bissue{1}),
\bfpage{193}--\blpage{218}
(\byear{1985})
\end{barticle}
\endbibitem

\bibitem[\protect\citeauthoryear{Vinh et~al.}{2010}]{nmi}
\begin{barticle}
\bauthor{\bsnm{Vinh}, \binits{N.X.}},
\bauthor{\bsnm{Epps}, \binits{J.}},
\bauthor{\bsnm{Bailey}, \binits{J.}}:
\batitle{{Information theoretic measures for clusterings comparison: Variants,
  properties, normalization and correction for chance}}.
\bjtitle{Journal of Machine Learning Research}
\bvolume{11}(\bissue{95}),
\bfpage{2837}--\blpage{2854}
(\byear{2010})
\end{barticle}
\endbibitem

\end{thebibliography}

\end{document}